\documentclass{article}
\pdfoutput=1
\usepackage{ijcai27}

\usepackage{times}
\usepackage{url}
\usepackage[hidelinks,
    pdftitle={BridgeJEV: Decoupling Causal Bias and Bridging Pathology Vision for Unified Histopathology Classification},
    pdfauthor={Yonghuang Wu, Dongqing Xie}
]{hyperref}
\usepackage[utf8]{inputenc}
\usepackage[small]{caption}
\usepackage{graphicx}
\usepackage{amsmath,amssymb,amsfonts}
\usepackage[table]{xcolor}
\definecolor{refgray}{HTML}{64748B}
\definecolor{bridgebg}{HTML}{EAF2FB}
\definecolor{diagbg}{HTML}{F5F6F8}
\definecolor{metriccol}{HTML}{F3F7FC}
\definecolor{gainblue}{HTML}{1B4F9C}
\definecolor{warnred}{HTML}{B91C1C}
\usepackage{booktabs}
\usepackage{tabularx}
\usepackage{multirow}
\usepackage{pifont}
\usepackage{placeins}
\usepackage{microtype}
\usepackage{stfloats}

\newcommand{\qmark}{\mbox{\scriptsize\ding{70}}}
\newcommand{\qsub}{\mbox{\tiny\ding{70}}}

\newcommand{\appseedsref}{Technical Appendix Table~\ref{tab:appendix_seeds}}
\newcommand{\appciref}{Technical Appendix Table~\ref{tab:appendix_ci}}
\newcommand{\appablationref}{Technical Appendix Table~\ref{tab:appendix_ablation_ds}}
\newcommand{\appcalref}{Technical Appendix Table~\ref{tab:appendix_calibration}}
\newcommand{\appproberef}{Technical Appendix Table~\ref{tab:appendix_vision_probe}}
\newcommand{\appsensref}{Technical Appendix Table~\ref{tab:appendix_bh_sensitivity}}
\newcommand{\apphyperref}{Technical Appendix Table~\ref{tab:appendix_hyperparams}}
\newcommand{\appstepref}{Technical Appendix Table~\ref{tab:appendix_step2}}
\newcommand{\appnolcref}{Technical Appendix Table~\ref{tab:appendix_no_lc25000}}

\title{BridgeJEV: Decoupling Causal Bias and Bridging Pathology Vision for Unified Histopathology Classification}

\author{
    Yonghuang Wu$^{1,}$\thanks{Corresponding author. Email: 24110720122@m.fudan.edu.cn} \And
    Dongqing Xie$^2$
    \affiliations
    $^1$Fudan University \qquad $^2$Tongji University
}

\begin{document}

\maketitle
\thispagestyle{plain}

\begin{abstract}
Unifying organ-specific histopathology classifiers inside one vision--language model (VLM) faces two coupled problems. General medical vision encoders miss fine cellular morphology captured by pathology foundation models, while causal attention over serialized options ties predictions to display order. We propose BridgeJEV, a single-pass \emph{Jev} classifier that scores arbitrary text options without fixed heads. BridgeJEV injects frozen Virchow2 features into MedGemma-4B via a zero-initialized residual branch (\emph{PathoBridge}), isolates candidate spans under shared positional origins, and scores them with an equivariant set head. Across six benchmarks spanning four organs and 37 classes, one BridgeJEV model achieves 67.93\% Mean Balanced Accuracy. It matches six fine-tuned Virchow2 specialists and surpasses unified autoregressive VLMs by 3.9--5.3\,pp under matched training. Adding pathology vision under causal attention alone amplifies order bias, whereas pairing bridging with candidate isolation gains +3.73\,pp over native PathJev. Candidate isolation cuts prediction flips under option reversal to 0.21\%.
\end{abstract}

\section{Introduction}
\label{sec:intro}

\begin{figure}[t]
    \centering
    \includegraphics[width=0.96\columnwidth]{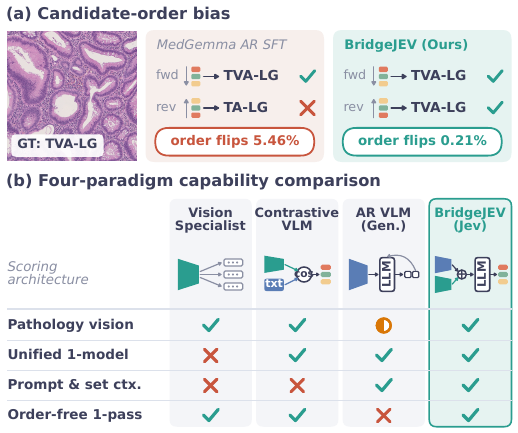}
    \caption{Failure modes and paradigm trade-offs in unified histopathology classification. (a)~Held-out UniToPatho ROI: reversing six options flips fine-tuned MedGemma-4B, while BridgeJEV stays invariant. Pills show held-out test flip rates ($N=6{,}211$; BridgeJEV: 0.21\% three-seed mean; Patho-R1-7B AR SFT: 20.45\%). TVA-LG and TA-LG denote tubulovillous and tubular adenoma with low-grade dysplasia. (b)~Four-paradigm comparison of generative AR VLMs and decision-native Jev models. The half-circle marks backbone-dependent pathology vision (MedGemma vs.\ Patho-R1).}
    \label{fig:teaser}
\end{figure}

Self-supervised pathology encoders such as UNI~\cite{uni} and Virchow2~\cite{virchow2} achieve strong accuracy on hematoxylin and eosin (H\&E) patch classification across organs~\cite{unitopatho,breakhis,bcss,sicapv2,huncrc,lc25000}. When paired with linear probes or Low-Rank Adaptation (LoRA)~\cite{lora}, however, each organ and diagnostic taxonomy still demands a separate fixed-head classifier (Figure~\ref{fig:teaser}(b)).

Vision--language models (VLMs) offer a single multi-organ model conditioned on an H\&E region of interest (ROI), a prompt, and text class labels~\cite{llavamed,quiltllava,medgemma,pathor1}. Contrastive pathology VLMs~\cite{plip,conch} score options order-free via cosine similarity, but they match each caption in isolation without prompt or candidate-set context. Decision-native \emph{Jev} (``System One'') models~\cite{omnimedjev,jeva,pathjev} instead turn autoregressive backbones into single-pass classifiers. They score variable text option sets directly without autoregressive decoding, option letters, or fixed output heads. Two obstacles limit existing medical VLMs and causal Jev models~\cite{medgemma,pathor1,pathjev} on multi-organ pathology:
\begin{enumerate}
    \item \textbf{Limited Pathology Vision.} MedGemma-4B-IT~\cite{medgemma} uses MedSigLIP~\cite{siglip}, which trails Virchow2 by 8.11\,pp under frozen probing (\appproberef). Replacing the native vision tower outright would discard pretrained vision--language alignment~\cite{eyeswideshut}.
    \item \textbf{Causal Order Bias.} Autoregressive VLMs and causal Jev models process serialized options left to right. Option-letter priors~\cite{zheng2024large} and sequential Rotary Position Embeddings (RoPE) then tie diagnoses to display order (Figure~\ref{fig:teaser}(a)). Reversing option order flips 20.45\% of Patho-R1-7B predictions, and more than half of test ROIs change labels across 20 random orderings.
\end{enumerate}

Permutation-invariant LLM architectures such as Set-LLM~\cite{setllm} and InvariRank~\cite{invarirank} remove structural order leakage through block-diagonal attention masks and shared positional origins. In pathology VLMs, however, vision quality and option ordering interact. Injecting Virchow2 features under causal attention worsens order flips and yields no significant accuracy gain. Pairing vision bridging with candidate isolation instead delivers a statistically significant +3.73\,pp lift over native PathJev.

We propose BridgeJEV, a three-stage, single-pass Jev classifier (Figure~\ref{fig:arch}) combining a frozen Virchow2 residual bridge (\emph{PathoBridge})~\cite{flamingo,controlnet}, candidate-isolated attention, and PathJev's equivariant MedJevHead~\cite{pathjev}. Our contributions are:
\begin{itemize}
    \item \textbf{Residual Pathology Bridging.} PathoBridge adds frozen Virchow2 tokens to MedGemma-4B with zero-initialized projection weights, which stabilizes early adaptation across both Jev and autoregressive backbones.
    \item \textbf{Order-Invariant Jev Scoring.} Pairing PathoBridge with candidate isolation lifts native PathJev by +3.73\,pp and lowers prediction flips under option reversal to 0.21\%.
    \item \textbf{Four-Paradigm Evaluation.} Across six datasets (37 classes), one BridgeJEV model reaches 67.93\% Mean BA. In a single pass, it matches six Virchow2 specialists and outperforms fine-tuned unified autoregressive VLMs.
\end{itemize}

\section{Related Work}
\label{sec:related}

\subsection{Pathology Vision Encoders and Multimodal Fusion}
Large WSI-pretrained encoders including UNI~\cite{uni}, Virchow2~\cite{virchow2}, and Digepath~\cite{digepath} learn rich tissue representations from millions of slides, but downstream use relies on task-specific heads. Contrastive models such as PLIP~\cite{plip}, CONCH~\cite{conch}, and PathoCLIP-B~\cite{pathor1} unify label spaces through image--text similarity, though without task prompts or joint reasoning across candidate sets. In general multimodal learning, multi-encoder fusion strengthens visual grounding~\cite{eyeswideshut}, and zero-initialized residual gates~\cite{flamingo,controlnet} preserve pretrained behavior at step zero. PathoBridge brings this zero-initialized residual design to pathology VLMs.

\subsection{Medical VLMs and Jev Classifiers}
Instruction-tuned VLMs such as LLaVA-Med~\cite{llavamed}, Quilt-LLaVA~\cite{quiltllava}, MedGemma-4B-IT~\cite{medgemma}, and Patho-R1-7B~\cite{pathor1} handle multiple tasks via prompts, at the cost of decoding overhead and sensitivity to option letters. Decision-native Jev architectures~\cite{omnimedjev,jeva,pathjev} eliminate token generation and score text candidates in one pass. In particular, PathJev~\cite{pathjev} applies MedJevHead on top of MedGemma with standard causal candidate serialization. BridgeJEV keeps MedJevHead while introducing PathoBridge and in-backbone candidate isolation to address both visual and ordering failures.

\subsection{Order Bias and Permutation-Invariant Attention}
Multiple-choice order sensitivity stems from symbol priors and asymmetric causal context across serialized options~\cite{zheng2024large}. Recent work including Set-LLM~\cite{setllm}, InvariRank~\cite{invarirank}, and Liu et al.~\shortcite{liu2026order} enforces order invariance via block-diagonal masks and shared positional offsets. BridgeJEV adapts prefix-shared candidate isolation with a read-only summary token to dual-stream pathology VLMs so that option scoring stays invariant to display order.

\section{Methodology}
\label{sec:method}

\begin{figure*}[t]
    \centering
    \includegraphics[width=0.96\textwidth]{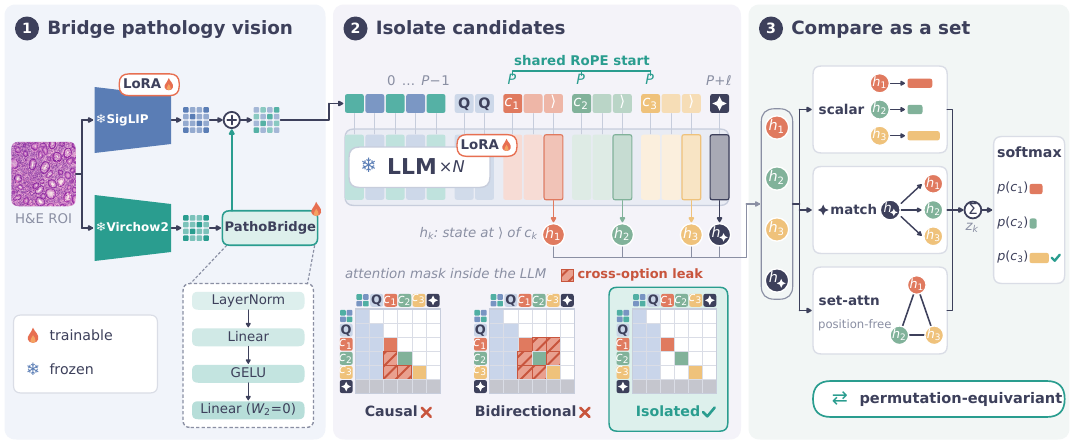}
    \caption{Overview of BridgeJEV. \textbf{(1)~Bridge pathology vision:} frozen Virchow2 spatial and global tokens pass through PathoBridge, a zero-initialized residual MLP ($\mathbf{W}_2=\mathbf{0}$), and enrich MedGemma's projected MedSigLIP tokens while LoRA adapts the native vision tower and LLM. \textbf{(2)~Isolate candidates:} each span $c_k$ ends in key marker $\rangle$, begins at shared RoPE offset $P$, and attends only to the image, prompt $Q$, and itself. The trailing summary marker \qmark\ at offset $P+\ell$ ($\ell=\max_k(e_k-s_k)$) reads over $[0, q_{\qsub}]$ without feeding back into candidates; red hatched cells mark cross-option attention leakage (blocked in the isolated mask). \textbf{(3)~Compare as a set:} MedJevHead~\protect\cite{pathjev} combines scalar scoring, \qmark\ matching, and position-free Set-Attention (Equation~\eqref{eq:head}). The H\&E tile is contrast-adjusted for display.}
    \label{fig:arch}
\end{figure*}

Given an H\&E ROI image $I$, a diagnostic prompt $Q$, and an unordered set of $K$ class descriptions $\mathcal{C}=\{c_1,\dots,c_K\}$, BridgeJEV predicts $K$-way logits in one forward pass (Figure~\ref{fig:arch}).

\subsection{Single-Pass Jev Interface}
\label{sec:interface}
Following PathJev~\cite{omnimedjev,pathjev}, BridgeJEV packs the image, prompt $Q$, and $K$ bulleted spans ``\mbox{-} $\langle c_k\rangle\,\rangle$'' into one sequence, where $\langle c_k\rangle$ is the class-name text and $\rangle$ is a reserved key marker. A trailing summary marker \qmark\ closes the sequence (token IDs and prompt templates appear in \apphyperref). Inputs contain only the image, prompt, and text class names, without option letters or dataset tags. Because the image and prompt prefix is encoded once, the same model handles variable candidate counts ($K \in [4, 9]$) without decoding or task-specific heads.

\subsection{Stage 1: Bridging Pathology Vision with PathoBridge}
\label{sec:pathobridge}
To supply fine cellular morphology without disrupting MedGemma's pretrained vision--language alignment, BridgeJEV keeps MedSigLIP intact and injects frozen Virchow2~\cite{virchow2} features via a residual branch.

During training, both encoders receive the same random $90^\circ$ rotations and flips before uncropped bicubic resizing to their native resolutions. At test time, images are resized without geometric augmentation. MedGemma-4B-IT maps the $896\times896$ view through MedSigLIP and its projector to 256 tokens $\mathbf{V}_{\mathrm{SigLIP}} \in \mathbb{R}^{256 \times D}$ ($D=2560$) on a $16\times16$ grid. Frozen Virchow2 (ViT-H/14) encodes the $224\times224$ view into a class token $\mathbf{f}_{\mathrm{cls}}$, four register tokens, and 256 patch tokens $\mathbf{F}_{\mathrm{pat}}$ of width 1280. Dropping the non-spatial registers leaves a matching $16\times16$ patch grid. We concatenate $\mathbf{f}_{\mathrm{cls}}$ onto each patch token to form $\mathbf{X}_{\mathrm{path}} = [\mathbf{F}_{\mathrm{pat}} \,\|\, \mathbf{1}_{256}\otimes \mathbf{f}_{\mathrm{cls}}] \in \mathbb{R}^{256 \times 2560}$, then map it into MedGemma's visual stream with a 512-unit bottleneck MLP:
\begin{equation}
\begin{aligned}
    \mathbf{H}_{\mathrm{path}} &= \mathrm{GELU}\bigl(\mathrm{LN}(\mathbf{X}_{\mathrm{path}})\mathbf{W}_1^\top + \mathbf{1}_{256}\mathbf{b}_1^\top\bigr), \\
    \mathbf{V}_{\mathrm{in}} &= \mathbf{V}_{\mathrm{SigLIP}} + \mathbf{H}_{\mathrm{path}}\mathbf{W}_2^\top + \mathbf{1}_{256}\mathbf{b}_2^\top,
\end{aligned}
\label{eq:bridge}
\end{equation}
with $\mathbf{W}_1 \in \mathbb{R}^{512 \times 2560}$ and $\mathbf{W}_2 \in \mathbb{R}^{2560 \times 512}$. We initialize $\mathbf{W}_2 = \mathbf{0}$ and $\mathbf{b}_2 = \mathbf{0}$~\cite{flamingo,controlnet} while keeping $\mathbf{W}_1$ random. At step zero, the pretrained visual stream passes through unchanged. Random $\mathbf{W}_1$ produces nonzero hidden activations so $\mathbf{W}_2$ receives nonzero gradients on step one, after which gradients flow back into $\mathbf{W}_1$ without early training instability (\appstepref).

\subsection{Stage 2: Candidate-Isolated Attention with Shared-Start RoPE}
\label{sec:isolated}
Under standard causal masking, candidate $c_j$ attends to earlier options $\{c_1,\dots,c_{j-1}\}$ at increasing RoPE positions. Unmasked bidirectional attention across shared-RoPE options instead leaks context across candidates (Figure~\ref{fig:arch}(2)). Adapting Set-LLM~\cite{setllm} and InvariRank~\cite{invarirank}, we define a custom attention mask $\mathbf{M} \in \{0,1\}^{L \times L}$ and shared-origin positions $\mathbf{p} \in \mathbb{Z}_{\ge 0}^{L}$. Each sequence consists of a prefix $[0, P)$, candidate spans $[s_k, e_k)$ with maximum span length $\ell = \max_k(e_k - s_k)$, and a suffix $[q_{\qsub}, L)$ starting at \qmark:
\begin{equation}
    p_t = \begin{cases}
        t, & 0 \le t < P, \\
        P + (t - s_k), & t \in [s_k, e_k),\; 1 \le k \le K, \\
        P + \ell + (t - q_{\qsub}), & t \ge q_{\qsub}.
    \end{cases}
    \label{eq:rope}
\end{equation}
Prefix tokens retain MedGemma's native mask. Each candidate token $t \in [s_k, e_k)$ attends strictly to $[0, P)$ and $[s_k, t]$, with all cross-candidate entries masked ($\mathbf{M}_{t,t'}=0$). The trailing summary marker \qmark\ at $q_{\qsub}$ attends read-only over $[0, q_{\qsub}]$ from offset $P+\ell$, while earlier tokens cannot attend to \qmark\ ($\mathbf{M}_{t, q_{\qsub}}=0$ for $t < q_{\qsub}$). Under any option permutation $\pi$, every candidate state $\mathbf{h}_k$ at $\rangle$ and the summary state $\mathbf{h}_{\qsub}$ at \qmark\ remain invariant.

\subsection{Stage 3: Equivariant Set Readout and Training Objective}
\label{sec:head}
To compare isolated candidates as an unordered set, we use PathJev's MedJevHead~\cite{pathjev}. Given layer-normalized states $\tilde{\mathbf{h}}_k = \mathrm{LN}(\mathbf{h}_k)$ and $\tilde{\mathbf{h}}_{\qsub} = \mathrm{LN}(\mathbf{h}_{\qsub})$, the score for option $k$ is:
\begin{equation}
\begin{aligned}
    z_k &= \underbrace{\mathbf{w}_s^\top \tilde{\mathbf{h}}_k + b_s}_{\text{Independent scalar}}
        + \underbrace{\frac{\mathbf{q}_{\qsub}^\top \mathbf{k}_k}{\sqrt{d_a}}}_{\text{Global \qmark\ match}} \\
        &\quad + \underbrace{\mathbf{w}_o^\top \tanh\!\bigl(\mathbf{u}_k + \mathrm{MHA}(\mathbf{U})_k\bigr)}_{\text{Equivariant Set-Attention}},
\end{aligned}
\label{eq:head}
\end{equation}
where $\mathbf{q}_{\qsub} = \mathbf{W}_q \tilde{\mathbf{h}}_{\qsub}$, $\mathbf{k}_k = \mathbf{W}_k \tilde{\mathbf{h}}_k$, and $\mathbf{u}_k = \mathbf{W}_u [\tilde{\mathbf{h}}_k \,\|\, \log K] \in \mathbb{R}^{d_a}$ (affine bias terms in these linear projections and the output layer are omitted for brevity). Stacking $\mathbf{U} = [\mathbf{u}_1,\dots,\mathbf{u}_K]^\top$ feeds position-free self-attention $\mathrm{MHA}(\mathbf{U})$. Keeping only the first scalar term gives our \emph{Independent Head} control. During training, we shuffle all $K$ candidates uniformly per step and minimize unweighted $K$-way cross-entropy $\mathcal{L}_{\mathrm{CE}} = -\log\bigl(\exp(z_y) / \sum_{j=1}^{K}\exp(z_j)\bigr)$.

\subsection{Implementation and Evaluation Protocol}
\label{sec:protocol}
We fine-tune all unified VLMs with LoRA on all linear layers of the native vision tower and LLM, excluding the projector (\apphyperref). PathoBridge adds 2.63M parameters (width 512), and MedJevHead uses $d_a=128$ with four heads. Each unified VLM trains for 800 AdamW steps at batch size 32 under identical schedules, augmentations, and option shuffles. Autoregressive SFT baselines supervise next-token cross-entropy on lettered options (A--I) and score option-letter logits in a single forward pass at inference without multi-step decoding.

All models share the disjoint training, validation, and test splits in Table~\ref{tab:datasets}. We select checkpoints by validation Mean BA over steps $\{200, 400, 600, 800\}$ and report performance on the held-out test set. Mean BA, Macro-F1, and Min Rec.\ average per-dataset balanced accuracy, macro F1, and minimum per-class recall equally across the six datasets (not a 37-class global minimum). Flip reports top-1 disagreement between forward and reversed option orders. Post-hoc calibration fits one scalar temperature $T_{\mathrm{val}}$ on validation macro NLL. Mean BA differences use paired cluster-bootstrap 95\% confidence intervals ($B=2{,}000$), averaging over present classes when rare BreakHis-8 or HunCRC draws omit a class (\appciref).

\begin{table}[t]
\centering
\fontsize{9}{10.5}\selectfont
\setlength{\tabcolsep}{1.4pt}
\renewcommand{\arraystretch}{1.16}
\begin{tabularx}{\columnwidth}{@{}lXcrrr@{}}
\toprule
Dataset & Organ (Task) & $K$ & \shortstack[r]{Train\\(Grps)} & \shortstack[r]{Val\\(Grps)} & \shortstack[r]{Test\\(Grps)} \\
\midrule
BCSS & Breast (TME) & 5 & 4,698\,(75) & 96\,(25) & 410\,(25) \\
BreakHis-8 & Breast (Subtype) & 8 & 3,180\,(50) & 128\,(14) & 933\,(18) \\
HunCRC & Colorectal (Biopsy) & 9 & 3,221\,(120) & 144\,(32) & 961\,(40) \\
LC25000 & Lung \& Colon & 5 & 3,000\,(350) & 100\,(50) & 800\,(100) \\
SICAPv2 & Prostate (Gleason) & 4 & 2,918\,(95) & 96\,(29) & 800\,(31) \\
UniToPatho & Colorectal (Polyp) & 6 & 4,037\,(132) & 96\,(24) & 2,307\,(87) \\
\midrule
\multicolumn{2}{@{}l}{\textbf{Total (6 Datasets, 4 Organs)}} & \textbf{37} & \textbf{21,054} & \textbf{660} & \textbf{6,211} \\
\bottomrule
\end{tabularx}
\par\vspace{3pt}
\begin{minipage}{\columnwidth}{\fontsize{9}{10.2}\selectfont \textit{Notes:} Grouping units follow upstream cohort structure (WSI/case, slide, or source bucket); full class lists and prompts appear in \apphyperref.}\end{minipage}
\caption{Six-Dataset Histopathology Benchmark Spanning Four Organs and 37 Classes (27,925 ROIs) Across Disjoint Training, Validation, and Test Splits.}
\label{tab:datasets}
\end{table}

\section{Experiments}
\label{sec:experiments}

\subsection{Benchmark and Modeling Paradigms}
\label{sec:exp_setup}

\begin{table*}[t]
\centering
\fontsize{9}{10.4}\selectfont
\setlength{\tabcolsep}{1.5pt}
\renewcommand{\arraystretch}{1.17}
\begin{tabularx}{\textwidth}{@{}Xccccccccccc@{}}
\toprule
 & & \multicolumn{4}{c}{Aggregate Metrics (\%)} & \multicolumn{6}{c}{Per-Dataset Balanced Accuracy (\%)} \\
\cmidrule(lr){3-6} \cmidrule(lr){7-12}
Model & \# & Mean BA & Macro-F1 & Min Rec. & Flip $\downarrow$ & BCSS & BreakHis-8 & HunCRC & LC25000 & SICAPv2 & UniToPatho \\
\midrule
\multicolumn{12}{@{}l}{\textit{\textcolor{refgray}{Contrastive Vision--Language}}} \\
CONCH (Zero-Shot) & 1 & 41.88 & 37.32 & 11.59 & -- & 69.78 & 18.80 & 31.06 & 66.25 & 34.62 & 30.75 \\
PathoCLIP-B (Zero-Shot) & 1 & 39.25 & 34.96 & 4.88 & -- & 59.23 & 25.05 & 18.93 & 67.12 & 43.75 & 21.42 \\
CONCH (Linear Probe) & 6 & 65.24 & 62.69 & 43.76 & -- & 83.64 & 26.32 & 51.35 & 98.12 & 76.88 & \underline{55.12} \\
PathoCLIP-B (Linear Probe) & 6 & 63.39 & 61.19 & 43.80 & -- & 84.70 & 32.91 & 45.81 & 95.75 & 67.00 & 54.16 \\
\midrule
\multicolumn{12}{@{}l}{\textit{\textcolor{refgray}{Pathology Vision Foundation Specialists (6 Per-Dataset Models)}}} \\
UNI (Frozen Linear) & 6 & 64.55 & 60.82 & 39.74 & -- & 80.58 & \textbf{33.46} & 48.00 & 98.50 & 74.25 & 52.53 \\
Digepath (Frozen Linear) & 6 & 64.69 & 61.67 & 38.42 & -- & 78.33 & 32.28 & 47.79 & \underline{98.75} & 73.12 & \textbf{57.85} \\
Virchow2 (Frozen Linear) & 6 & 66.83 & 64.86 & 43.82 & -- & 85.59 & 31.33 & \underline{53.12} & 98.62 & 80.50 & 51.85 \\
UNI + LoRA (5-ep) & 6 & 65.19 & 61.45 & 40.98 & -- & \textbf{87.05} & \textbf{33.46} & 48.19 & 98.50 & 74.25 & 49.72 \\
Digepath + LoRA (5-ep) & 6 & 66.44 & 63.48 & 42.74 & -- & 82.24 & 32.53 & 47.79 & \underline{98.75} & 79.50 & \textbf{57.85} \\
Virchow2 + LoRA (5-ep) & 6 & \underline{67.36} & \underline{65.39} & 44.00 & -- & \underline{86.84} & 30.98 & \textbf{53.19} & 98.62 & 82.25 & 52.26 \\
\midrule
\multicolumn{12}{@{}l}{\textit{\textcolor{refgray}{Unified Autoregressive VLMs (Single Text-Conditioned Model)}}} \\
MedGemma-4B (Zero-Shot) & 1 & 32.48 & 25.54 & 1.31 & -- & 44.18 & 11.48 & 19.29 & 52.00 & 47.12 & 20.79 \\
Patho-R1-7B (Zero-Shot) & 1 & 32.89 & 32.47 & 19.59 & -- & 72.37 & 11.34 & 17.89 & 38.88 & 36.25 & 20.60 \\
MedGemma-4B + LoRA (AR SFT) & 1 & 64.04 & 62.64 & 43.32 & \underline{5.46} & 80.77 & 28.34 & 48.07 & \underline{98.75} & 82.88 & 45.44 \\
Patho-R1-7B + LoRA (AR SFT) & 1 & 62.59 & 60.33 & 43.44 & 20.45 & 86.22 & 31.59 & 42.96 & 96.50 & 72.00 & 46.26 \\
\midrule
\multicolumn{12}{@{}l}{\textit{\textcolor{refgray}{Unified Decision-Native Jev Models (Single Text-Conditioned Model)}}} \\
Native PathJev (Causal, no Bridge) & 1 & 64.41 & 61.42 & \textbf{46.41} & 8.98 & 85.32 & 27.99 & 47.05 & 97.25 & \underline{83.75} & 45.08 \\
\rowcolor{bridgebg} \textbf{BridgeJEV (Ours, Seed 3)} & 1 & \textbf{68.14} & \textbf{65.92} & \underline{45.13} & \textbf{0.23} & 86.14 & \underline{33.37} & 48.82 & \textbf{99.75} & \textbf{86.00} & 54.75 \\
\midrule
\multicolumn{12}{@{}l}{\textit{\textcolor{refgray}{Closed-Set Feature Separability Reference (6 Per-Dataset Linear Heads, No LLM)}}} \\
\rowcolor{diagbg} \textit{Virchow2+SigLIP (Concat Probe)} & 6 & 68.91 & 65.42 & 41.21 & -- & 86.28 & 35.83 & 50.86 & 98.62 & 79.00 & 62.89 \\
\bottomrule
\end{tabularx}
\par\vspace{3pt}
\begin{minipage}{\textwidth}{\fontsize{9}{10.1}\selectfont \textit{Notes:} \# counts deployed models/heads across six datasets. Fine-tuned VLMs share identical splits, 800-step budgets, and default seed~3; across three seeds, BridgeJEV averages \textbf{67.93$\pm$0.24\%} Mean BA, 65.83$\pm$0.10\% Macro-F1, 44.73$\pm$1.26\% Min Rec., and 0.21$\pm$0.11\% flips (\appseedsref). Flip measures forward-vs.-reversed option disagreement (`--': order-free feature heads/cosine matching or unevaluated zero-shot AR baselines).}\end{minipage}
\caption{Main Held-Out Test Comparison Across Four Paradigms ($N = 6{,}211$ ROIs, 37 Classes). \textbf{Bold} and \underline{Underline} Mark Best and Second-Best Scores Among the 15 External Baselines and Matched-Seed BridgeJEV (Excluding the Six-Head Dual-Vision Feature Reference).}
\label{tab:master_test}
\end{table*}

\begin{table*}[t]
\centering
\fontsize{9}{10.4}\selectfont
\setlength{\tabcolsep}{2.1pt}
\renewcommand{\arraystretch}{1.18}
\begin{tabularx}{\textwidth}{@{}Xccccccccc@{}}
\toprule
 & \multicolumn{3}{c}{Components} & \multicolumn{5}{c}{Held-Out Test Metrics (\%)} & \\
\cmidrule(lr){2-4} \cmidrule(lr){5-9}
Variant & Bridge & Iso-Attn & Set-Head & Mean BA & Macro-F1 & Min Rec. & Worst BA & Flip $\downarrow$ & $\Delta$ BA (95\% CI) \\
\midrule
Native PathJev (Causal, no Bridge) & -- & -- & \ding{51} & 64.41 & 61.42 & \textbf{46.41} & 62.63 & \textcolor{warnred}{\textbf{8.98$^{\dagger}$}} & \textcolor{gainblue}{\textbf{+3.73$^{\ast}$}} [+1.69, +7.21] \\
w/o PathoBridge (Iso-Attn only) & -- & \ding{51} & \ding{51} & 65.28 & 64.05 & 44.82 & 65.21 & 0.31 & \textcolor{gainblue}{\textbf{+2.86$^{\ast}$}} [+0.32, +6.05] \\
Causal Attention + PathoBridge & \ding{51} & -- & \ding{51} & 65.06 & 61.75 & 40.27 & 59.35 & \textcolor{warnred}{\textbf{26.89$^{\dagger}$}} & \textcolor{gainblue}{\textbf{+3.08$^{\ast}$}} [+0.83, +5.56] \\
\midrule
Independent Head (no Set-Head) & \ding{51} & \ding{51} & -- & 67.42 & 65.15 & 42.99 & 67.37 & \textbf{0.13} & +0.72 [$-$0.31, +1.78] \\
\rowcolor{bridgebg} \textbf{BridgeJEV (Full, Seed 3)} & \ding{51} & \ding{51} & \ding{51} & \textbf{68.14} & \textbf{65.92} & 45.13 & \textbf{68.09} & 0.23 & Ref. \\
\midrule
\multicolumn{10}{@{}l}{\textit{\textcolor{refgray}{Cross-Paradigm Bridge Control (Autoregressive SFT on Matched Seed~3)}}} \\
\rowcolor{diagbg} AR-SFT + PathoBridge (C1) & \ding{51} & -- & -- & 68.49 & 66.39 & 44.14 & 67.32 & \textcolor{warnred}{\textbf{4.35}} & $-$0.35 [$-$2.00, +0.83] \\
\bottomrule
\end{tabularx}
\par\vspace{3pt}
\begin{minipage}{\textwidth}{\fontsize{9}{10.1}\selectfont \textit{Notes:} $\Delta$ BA reports Full BridgeJEV minus Variant (pp) with paired cluster-bootstrap 95\% CIs ($B = 2{,}000$). $^{\ast}$(\textcolor{gainblue}{\textbf{bold blue}}) marks 95\% CIs $>0$; $^{\dagger}$(\textcolor{warnred}{\textbf{bold red}}) flags $>5\%$ flips. Alone over Native PathJev, isolation adds +0.87\,pp and causal PathoBridge adds +0.65\,pp (both non-significant); pairing both yields +3.73\,pp$^{\ast}$ (+2.21\,pp interaction trend, 95\% CI [$-$0.76, +4.74]; \appciref). Bold marks best within Jev variants; C1 matches BridgeJEV in Mean BA but retains 4.35\% flips and lower Worst BA.}\end{minipage}
\caption{Complete $2\times 2$ Orthogonal Ablation Over Native PathJev, Readout Ablation, and Bridged AR Control (C1) on Held-Out Test (Matched Seed~3, $N = 6{,}211$). Pairing Both Stages Yields +3.73\,pp$^{\ast}$ Over Native PathJev (+2.21\,pp Interaction Trend) and Leads C1 in Worst-Case BA and Order Stability.}
\label{tab:ablation}
\end{table*}

We evaluate on six histopathology datasets spanning four organs and 37 classes (Table~\ref{tab:datasets}): BCSS~\cite{bcss}, BreakHis-8~\cite{breakhis}, HunCRC~\cite{huncrc}, LC25000~\cite{lc25000}, SICAPv2~\cite{sicapv2}, and UniToPatho~\cite{unitopatho} (taxonomies and hyperparameters in \apphyperref). Single-model rows in Tables~\ref{tab:master_test}--\ref{tab:reliability} share the same seed (seed~3), while BridgeJEV is additionally evaluated across three random seeds (full per-seed results and standard deviations in Table~\ref{tab:master_test} and \appseedsref).

We evaluate four modeling paradigms on all 6,211 held-out test ROIs (Table~\ref{tab:master_test}). Contrastive and specialist baselines cover CONCH~\cite{conch}, PathoCLIP-B~\cite{pathor1}, and six-model specialists built on UNI~\cite{uni}, Digepath~\cite{digepath}, Virchow2~\cite{virchow2}, and a six-head Virchow2+MedSigLIP probe. Unified models include MedGemma-4B-IT~\cite{medgemma} and Patho-R1-7B~\cite{pathor1} (zero-shot and 800-step LoRA SFT), alongside BridgeJEV, its $2\times 2$ ablations over native PathJev~\cite{pathjev}, and \emph{Independent Head}.

\subsection{Main Four-Paradigm Comparison}
\label{sec:exp_main}

\paragraph{Unified VLMs.}
BridgeJEV outperforms both matched-backbone and larger autoregressive VLMs (Table~\ref{tab:master_test}; Technical Appendix Figure~S1). Across three seeds, a single BridgeJEV model averages 67.93\% Mean BA (\appseedsref). On matched seed~3, BridgeJEV beats MedGemma-4B AR SFT by +4.10\,pp and Patho-R1-7B AR SFT by +5.55\,pp (Figure~\ref{fig:order_ci}(a); \appciref). The largest gains appear on fine-grained ordinal grading in SICAPv2 and UniToPatho. BridgeJEV also generalizes when class labels are replaced at test time with unseen clinical synonyms or paraphrases and stays ahead of canonical AR VLMs without retraining (\appstepref).

\paragraph{Zero-Shot and Contrastive Baselines.}
Zero-shot autoregressive VLMs stay below 33\% Mean BA on fine-grained histopathology (Table~\ref{tab:master_test}). Zero-shot CONCH reaches 41.88\% without task prompts or candidate-set context, and even fitting six task-specific linear probes on CONCH (65.24\%) still trails a single BridgeJEV model.

\paragraph{Specialists and Dual-Vision Probes.}
One BridgeJEV model matches six fine-tuned Virchow2+LoRA specialists in Mean BA (67.93\% vs.\ 67.36\%; \appciref). Across all 15 external baselines, it ranks first in Macro-F1 and trails only native PathJev in Min-Class Recall (Table~\ref{tab:master_test}). The six-head Virchow2+MedSigLIP probe reaches 68.91\% Mean BA because separate per-task hyperplanes fit linearly separable UniToPatho polyp grading well. BridgeJEV instead leads on SICAPv2 Gleason grading and minority-class recall without maintaining separate per-organ classifiers.

\subsection{Orthogonal \texorpdfstring{$2\times 2$}{2x2} Ablations and Cross-Paradigm Transfer}
\label{sec:exp_ablation}

Ablating PathoBridge and candidate isolation over native causal PathJev exposes a strong coupling between vision quality and option ordering (Table~\ref{tab:ablation}, Figure~\ref{fig:order_ci}(a)). Candidate isolation alone (\emph{w/o PathoBridge}) suppresses flips with a small, non-significant accuracy change. Adding PathoBridge under causal attention (\emph{Causal Attention + PathoBridge}) triples prediction flips to 26.89\% and pulls Worst BA down to 59.35\%. Pairing both stages lifts Mean BA significantly by +3.73\,pp over native PathJev, showing a positive +2.21\,pp interaction trend across UniToPatho, SICAPv2, and BCSS (\appciref, \appablationref).

Attaching PathoBridge to MedGemma-4B AR SFT (\emph{C1}) reaches 68.49\% Mean BA, a non-significant $-$0.35\,pp difference from BridgeJEV (Table~\ref{tab:ablation}). However, C1 still flips 4.35\% of ROIs under reversal and trails BridgeJEV in Worst BA (67.32\% vs.\ 68.09\%; \appstepref). Replacing MedJevHead with \emph{Independent Head} keeps most of the accuracy lift and low flip rate, while MedJevHead mostly aids minority-class recall.

\subsection{Order Reliability, Calibration, Latency, and Stability}
\label{sec:exp_reliability}

\begin{figure*}[b]
    \centering
    \includegraphics[width=0.96\textwidth]{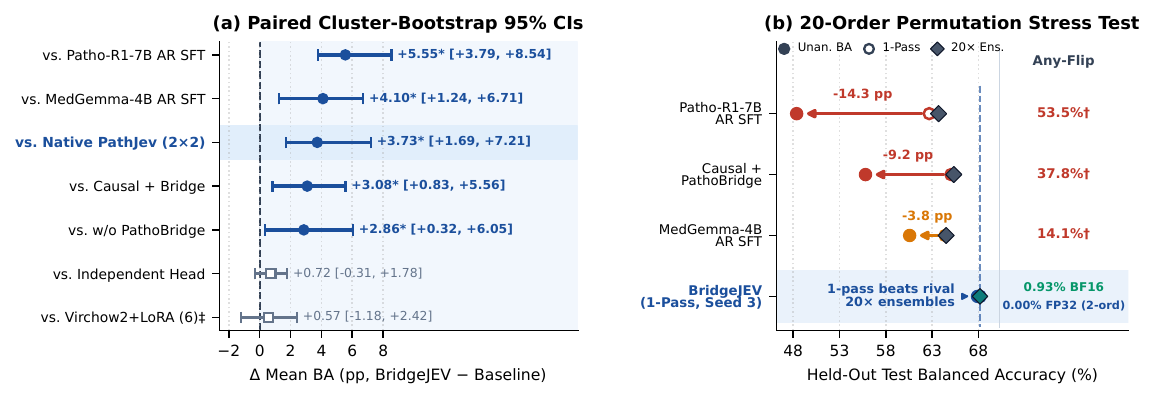}
    \caption{Statistical significance and 20-order permutation stress test on held-out test ROIs ($N = 6{,}211$). (a)~Paired cluster-bootstrap 95\% CIs ($B = 2{,}000$; $^{\ast}$: 95\% CI $>0$ on seed~3; $^{\ddagger}$: BridgeJEV three-seed mean vs.\ six Virchow2+LoRA specialists; \appciref). (b)~Across 20 random orderings (124,220 inferences per model), the three evaluated rival VLMs suffer severe unanimous drops ($-3.8$ to $-14.3$\,pp relative to 20-order mean BA) and high any-flip rates ($^{\dagger}$: $>5\%$). One forward pass of BridgeJEV outperforms all three rivals' 20-order probability ensembles.}
    \label{fig:order_ci}
\end{figure*}

\paragraph{Permutation Robustness.}
Across twenty random option orderings per ROI (Table~\ref{tab:reliability}, Figure~\ref{fig:order_ci}(b)), causal and autoregressive VLMs degrade sharply. Patho-R1-7B flips predictions on 53.45\% of ROIs and loses 14.32\,pp in unanimous BA relative to its 20-order mean BA (62.69\%), with substantial drops in MedGemma-4B AR and \emph{Causal Attention + PathoBridge} as well. Even full probability ensembles of these three rival VLMs trail a single BridgeJEV pass by at least 2.80\,pp, whereas BridgeJEV holds multi-order flips to 0.93\%.

Under default BF16 inference, BridgeJEV's small two-order residual flip rate comes solely from low-precision rounding near decision ties. Running in FP32 with TF32 disabled gives 0.00\% flips (Table~\ref{tab:reliability}; \appcalref).

\paragraph{Calibration.}
Fitting one scalar temperature on validation lowers BridgeJEV's test NLL to 0.904 on matched seed~3, the lowest among all unified VLMs, and halves 15-bin ECE (Table~\ref{tab:reliability}; \appcalref).

\paragraph{Inference Latency.}
At batch size~1, PathoBridge adds 29.9\,ms (+12.0\%) to GPU forward latency, giving 278.6\,ms per ROI including Virchow2 extraction (Table~\ref{tab:reliability}). Even compared with single-pass AR SFT baselines, BridgeJEV runs at roughly the same speed as Patho-R1-7B without needing multi-order ensembling.

\paragraph{Zero-Initialization Stability.}
\begin{table*}[t]
\centering
\fontsize{9}{10.4}\selectfont
\setlength{\tabcolsep}{2.2pt}
\renewcommand{\arraystretch}{1.18}
\begin{tabularx}{\textwidth}{@{}Xccccccccc@{}}
\toprule
 & & \multicolumn{3}{c}{2-Order (Fwd / Rev)} & \multicolumn{3}{c}{20-Order Stress Test} & \multicolumn{2}{c}{Calib.\ \& Speed} \\
\cmidrule(lr){3-5} \cmidrule(lr){6-8} \cmidrule(lr){9-10}
Unified Model & Size & Fwd BA & Worst BA & Flip $\downarrow$ & Unan.\ BA & Any-Flip $\downarrow$ & 20$\times$ Ens. & TS NLL $\downarrow$ & Lat.\ (ms) \\
\midrule
Patho-R1-7B + LoRA (AR SFT) & 7B & 62.59 & 57.74 & \textcolor{warnred}{\textbf{20.45$^{\dagger}$}} & \textcolor{warnred}{\textbf{48.37$^{\dagger}$}} & \textcolor{warnred}{\textbf{53.45$^{\dagger}$}} & 63.70 & 1.044 & 270.1 \\
MedGemma-4B + LoRA (AR SFT) & 4B & 64.04 & 62.86 & \textcolor{warnred}{\textbf{5.46$^{\dagger}$}} & 60.58 & \textcolor{warnred}{\textbf{14.09$^{\dagger}$}} & 64.52 & 1.029 & 242.9 \\
Causal Attention + PathoBridge & 4B+Virchow2 & 65.06 & 59.35 & \textcolor{warnred}{\textbf{26.89$^{\dagger}$}} & \textcolor{warnred}{\textbf{55.81$^{\dagger}$}} & \textcolor{warnred}{\textbf{37.84$^{\dagger}$}} & 65.34 & 0.958 & -- \\
w/o PathoBridge (Iso-Attn) & 4B & 65.28 & 65.21 & 0.31 & -- & -- & -- & 1.031 & 248.7 \\
\midrule
\rowcolor{bridgebg} \textbf{BridgeJEV (BF16, Seed 3)} & 4B+Virchow2 & \textbf{68.14} & \textbf{68.09} & \textbf{0.23} & \textbf{67.91} & \textbf{0.93} & \textbf{68.18} & \textbf{0.904} & 278.6 \\
\midrule
\rowcolor{metriccol} \multicolumn{10}{@{}l}{\textbf{FP32 Check (TF32 off, Seed~3):} \textcolor{gainblue}{\textbf{0.00\% flips}} (0/6,211; 0/14 BF16 flips), \textbf{68.11\%} Fwd/Worst BA, $\max|\Delta z| = 3.62\times 10^{-5}$.} \\
\bottomrule
\end{tabularx}
\par\vspace{3pt}
\begin{minipage}{\textwidth}{\fontsize{9}{10.1}\selectfont \textit{Notes:} Worst BA and Unan.\ BA require all evaluated orders (2 or 20 permutations; 124,220 inferences/model) to match ground truth ($^{\dagger}$: $>5\%$ flips or $>8$\,pp drop from 20-order mean BA: Patho-R1-7B 62.69\%, MedGemma-4B 64.41\%, Causal+Bridge 65.04\%, BridgeJEV 68.15\%). 20$\times$ Ens.\ averages predicted probabilities over 20 permutations (with cached vision features). TS NLL fits one scalar temperature strictly on validation (\appcalref). Lat.\ reports median batch-size-1 GPU forward time (36 balanced ROIs; Virchow2 standalone: 19.0\,ms; PathoBridge overhead: +29.9\,ms / +12.0\%). Three-seed BridgeJEV BF16 mean: 67.89\% Worst BA, 0.21\% flips, 0.911 TS NLL.}\end{minipage}
\caption{Two-Order and 20-Order Permutation Stress Tests, FP32 Precision Check, Calibrated Loss, and Single-Image GPU Latency Across Unified VLMs (Matched Seed~3, $N = 6{,}211$). Single-Pass BridgeJEV Exceeds 20-Order Ensembles of the Three Evaluated Rival VLMs.}
\label{tab:reliability}
\end{table*}

Validation trajectories show why zero-initialization matters (Technical Appendix Figure~S2; \appstepref). Zero-initialized BridgeJEV improves steadily through step~800, whereas \emph{Causal Attention + PathoBridge} peaks at step~200. Zeroing the trained PathoBridge branch at inference drops validation Mean BA by 25.99\,pp because the model relies heavily on Virchow2 features. A randomly initialized bridge (\emph{C3}) reaches 68.80\% Mean BA (a non-significant difference), but triggers an early feature-scale spike, oscillates across checkpoints, and worsens calibration and flip rates.

\section{Discussion and Conclusion}
\label{sec:conclusion}

\subsection{Limitations and Practical Trade-Offs}
\label{sec:limitations}

\paragraph{Scope and Inference Cost.}
Two practical constraints remain. First, while zero-retraining synonym substitution holds across rephrased labels (\appstepref), our benchmark evaluates training-seen organ taxonomies rather than unseen organs or pooled 37-way label sets. Second, running a 4B VLM takes 278.6\,ms per ROI, nearly 15$\times$ slower than standalone Virchow2 inference (19.0\,ms), so task-specific vision probes remain faster when a fixed label set suffices.

\paragraph{Rare Subtypes and Cohort Structure.}
Severe class imbalance remains difficult under finite cohorts: BreakHis-8 phyllodes tumor stays at 0.00\% recall across all fine-tuned MedGemma-based models (and 8.00\% for Patho-R1-7B), and modest patient counts widen confidence intervals. Due to compute budget, external baselines and ablations use a single matched seed, whereas BridgeJEV is evaluated across three seeds. Upstream cohort metadata is also imperfect in LC25000 (which lacks patient IDs) and BreakHis (where one slide stem partially overlaps across splits). Excluding overlapping BreakHis test ROIs (\appsensref) or omitting LC25000 altogether (\appnolcref) leaves every paradigm ranking unchanged. Extending BridgeJEV to whole-slide multiple-instance learning~\cite{clam} and multi-center cohorts is an important next step.

\subsection{Conclusion}
\label{sec:concl}
Unifying multi-organ histopathology classification inside one VLM requires addressing both visual representation and candidate-order bias. BridgeJEV pairs a zero-initialized Virchow2 residual bridge with candidate-isolated attention and an equivariant set head inside one forward pass. Our ablations show that stronger pathology vision alone amplifies causal order flips, while combining vision bridging with candidate isolation resolves both failure modes. Across six benchmarks, a single BridgeJEV model matches six fine-tuned pathology specialists while making predictions invariant to candidate display order.

\FloatBarrier
\clearpage

\section*{Ethical Statement}
All experiments use six public, de-identified human histopathology datasets (BCSS, BreakHis, HunCRC, LC25000, SICAPv2, and UniToPatho) and public checkpoints (MedGemma-4B-IT, Virchow2, UNI, Digepath, CONCH, and Patho-R1/PathoCLIP-B) under their academic research terms. No new patient records or tissue specimens were collected. BridgeJEV is a research framework evaluated on region-of-interest benchmarks and is not validated for clinical diagnosis. Because rare subtypes such as phyllodes tumor in BreakHis-8 still show low recall under limited cohort sizes, any clinical translation requires subgroup fairness auditing, pathologist oversight, and prospective multi-center validation. Code and split manifests will be released upon publication.

{\microtypesetup{expansion=false}\raggedright
\bibliographystyle{named}
\bibliography{references}

\begin{thebibliography}{}

\bibitem[\protect\citeauthoryear{Alayrac \bgroup \em et al.\egroup
  }{2022}]{flamingo}
Jean-Baptiste Alayrac, Jeff Donahue, Pauline Luc, Antoine Miech, Iain Barr,
  Yana Hasson, Karel Lenc, Arthur Mensch, Katherine Millican, Malcolm Reynolds,
  et~al.
\newblock Flamingo: a visual language model for few-shot learning.
\newblock {\em Advances in Neural Information Processing Systems},
  35:23716--23736, 2022.

\bibitem[\protect\citeauthoryear{Amgad \bgroup \em et al.\egroup }{2019}]{bcss}
Mohamed Amgad, Habiba Elfandy, Hagar Hussein, Lamees~A Atteya, Mai~AT Elsebaie,
  Lamia~S Abo~Elnasr, Rokia~A Sakr, Hazem~SE Salem, Ahmed~F Ismail, Anas~M
  Saad, et~al.
\newblock Structured crowdsourcing enables convolutional segmentation of
  histology images.
\newblock {\em Bioinformatics}, 35(18):3461--3467, 2019.

\bibitem[\protect\citeauthoryear{Barbano \bgroup \em et al.\egroup
  }{2021}]{unitopatho}
Carlo~Alberto Barbano, Daniele Perlo, Enzo Tartaglione, Attilio Fiandrotti,
  Luca Bertero, Paola Cassoni, and Marco Grangetto.
\newblock {UniToPatho}, a labeled histopathological dataset for colorectal
  polyps classification and adenoma dysplasia grading.
\newblock In {\em 2021 IEEE International Conference on Image Processing
  (ICIP)}, pages 76--80. IEEE, 2021.

\bibitem[\protect\citeauthoryear{Bito \bgroup \em et al.\egroup
  }{2026}]{invarirank}
Ethan Bito, Yongli Ren, and Estrid He.
\newblock One pass, any order: Position-invariant listwise reranking for
  {LLM}-based recommendation.
\newblock {\em arXiv preprint arXiv:2604.27599}, 2026.

\bibitem[\protect\citeauthoryear{Borkowski \bgroup \em et al.\egroup
  }{2019}]{lc25000}
Andrew~A Borkowski, Marilyn~M Bui, L~Brannon Thomas, Catherine~P Wilson,
  Lauren~A DeLand, and Stephen~M Mastorides.
\newblock Lung and colon cancer histopathological image dataset ({LC25000}).
\newblock {\em arXiv preprint arXiv:1912.12142}, 2019.

\bibitem[\protect\citeauthoryear{Chen \bgroup \em et al.\egroup }{2024}]{uni}
Richard~J Chen, Tong Ding, Ming~Y Lu, Drew~FK Williamson, Guillaume Jaume,
  Andrew~H Song, Bowen Chen, Andrew Zhang, Daniel Shao, Muhammad Shaban, et~al.
\newblock Towards a general-purpose foundation model for computational
  pathology.
\newblock {\em Nature medicine}, 30(3):850--862, 2024.

\bibitem[\protect\citeauthoryear{Egressy and St{\"u}hmer}{2026}]{setllm}
Beni Egressy and Jan St{\"u}hmer.
\newblock {Set-LLM}: A permutation-invariant {LLM}.
\newblock {\em Advances in Neural Information Processing Systems},
  38:62798--62834, 2026.

\bibitem[\protect\citeauthoryear{Hu \bgroup \em et al.\egroup }{2021}]{lora}
Edward~J Hu, Yelong Shen, Phillip Wallis, Zeyuan Allen-Zhu, Yuanzhi Li, Shean
  Wang, Lu~Wang, and Weizhu Chen.
\newblock {LoRA}: Low-rank adaptation of large language models.
\newblock {\em arXiv preprint arXiv:2106.09685}, 2021.

\bibitem[\protect\citeauthoryear{Huang \bgroup \em et al.\egroup }{2023}]{plip}
Zhi Huang, Federico Bianchi, Mert Yuksekgonul, Thomas~J Montine, and James Zou.
\newblock A visual--language foundation model for pathology image analysis
  using medical {Twitter}.
\newblock {\em Nature medicine}, 29(9):2307--2316, 2023.

\bibitem[\protect\citeauthoryear{Li and Wang}{2026}]{jeva}
Qi~Li and Xinchao Wang.
\newblock Jeva: System one models from first principles.
\newblock {\em arXiv preprint arXiv:2610.18773}, 2026.

\bibitem[\protect\citeauthoryear{Li \bgroup \em et al.\egroup
  }{2023}]{llavamed}
Chunyuan Li, Cliff Wong, Sheng Zhang, Naoto Usuyama, Haotian Liu, Jianwei Yang,
  Tristan Naumann, Hoifung Poon, and Jianfeng Gao.
\newblock {LLaVA-Med}: Training a large language-and-vision assistant for
  biomedicine in one day.
\newblock {\em Advances in Neural Information Processing Systems},
  36:28541--28564, 2023.

\bibitem[\protect\citeauthoryear{Liu \bgroup \em et al.\egroup
  }{2026}]{liu2026order}
Bodong Liu, Dongyoung Go, Sofian Zalouk, and Kilian~Q Weinberger.
\newblock Reducing order sensitivity in decision models.
\newblock {\em arXiv preprint arXiv:2611.31174}, 2026.

\bibitem[\protect\citeauthoryear{Lu \bgroup \em et al.\egroup }{2021}]{clam}
Ming~Y Lu, Drew~FK Williamson, Tiffany~Y Chen, Richard~J Chen, Matteo Barbieri,
  and Faisal Mahmood.
\newblock Data-efficient and weakly supervised computational pathology on
  whole-slide images.
\newblock {\em Nature biomedical engineering}, 5(6):555--570, 2021.

\bibitem[\protect\citeauthoryear{Lu \bgroup \em et al.\egroup }{2024}]{conch}
Ming~Y Lu, Bowen Chen, Drew~FK Williamson, Richard~J Chen, Ivy Liang, Tong
  Ding, Guillaume Jaume, Igor Odintsov, Long~Phi Le, Georg Gerber, et~al.
\newblock A visual-language foundation model for computational pathology.
\newblock {\em Nature medicine}, 30(3):863--874, 2024.

\bibitem[\protect\citeauthoryear{Pataki \bgroup \em et al.\egroup
  }{2022}]{huncrc}
B{\'a}lint~{\'A}rmin Pataki, Alex Olar, Dezs{\H{o}} Ribli, Adri{\'a}n Pesti,
  Endre Kontsek, Benedek Gy{\"o}ngy{\"o}si, Agnes Bilecz, Tekla Kov{\'a}cs,
  Krist{\'o}f~Attila Kov{\'a}cs, Zs{\'o}fia Kramer, et~al.
\newblock {HunCRC}: annotated pathological slides to enhance deep learning
  applications in colorectal cancer screening.
\newblock {\em Scientific data}, 9(1):370, 2022.

\bibitem[\protect\citeauthoryear{Sellergren \bgroup \em et al.\egroup
  }{2025}]{medgemma}
Andrew Sellergren, Sahar Kazemzadeh, Tiam Jaroensri, Atilla Kiraly, Madeleine
  Traverse, Timo Kohlberger, Shawn Xu, Fayaz Jamil, C{\'\i}an Hughes, Charles
  Lau, et~al.
\newblock {MedGemma} technical report.
\newblock {\em arXiv preprint arXiv:2507.05201}, 2025.

\bibitem[\protect\citeauthoryear{Seyfioglu \bgroup \em et al.\egroup
  }{2024}]{quiltllava}
Mehmet~Saygin Seyfioglu, Wisdom~O Ikezogwo, Fatemeh Ghezloo, Ranjay Krishna,
  and Linda Shapiro.
\newblock {Quilt-LLaVA}: Visual instruction tuning by extracting localized
  narratives from open-source histopathology videos.
\newblock In {\em 2024 IEEE/CVF Conference on Computer Vision and Pattern
  Recognition (CVPR)}, pages 13183--13192. IEEE, 2024.

\bibitem[\protect\citeauthoryear{Silva-Rodr{\'\i}guez \bgroup \em et al.\egroup
  }{2020}]{sicapv2}
Julio Silva-Rodr{\'\i}guez, Adri{\'a}n Colomer, Mar{\'\i}a~A Sales, Rafael
  Molina, and Valery Naranjo.
\newblock Going deeper through the {Gleason} scoring scale: An automatic
  end-to-end system for histology prostate grading and cribriform pattern
  detection.
\newblock {\em Computer methods and programs in biomedicine}, 195:105637, 2020.

\bibitem[\protect\citeauthoryear{Spanhol \bgroup \em et al.\egroup
  }{2015}]{breakhis}
Fabio~A Spanhol, Luiz~S Oliveira, Caroline Petitjean, and Laurent Heutte.
\newblock A dataset for breast cancer histopathological image classification.
\newblock {\em {IEEE} Transactions on Biomedical Engineering},
  63(7):1455--1462, 2015.

\bibitem[\protect\citeauthoryear{Tang and Chen}{2026}]{omnimedjev}
Luyao Tang and Cheng Chen.
\newblock {OmniMed-Jev}: Calibrating {LVLM} confidence for trustworthy medical
  multimodal decisions via system one.
\newblock {\em arXiv preprint arXiv:2610.00381}, 2026.

\bibitem[\protect\citeauthoryear{Tommasino and Rinaldi}{2026}]{pathjev}
Cristian Tommasino and Antonio~M Rinaldi.
\newblock {PathJev}: Decision-native vision-language modelling for
  histopathology.
\newblock {\em arXiv preprint arXiv:2610.32478}, 2026.

\bibitem[\protect\citeauthoryear{Tong \bgroup \em et al.\egroup
  }{2024}]{eyeswideshut}
Shengbang Tong, Zhuang Liu, Yuexiang Zhai, Yi~Ma, Yann LeCun, and Saining Xie.
\newblock Eyes wide shut? exploring the visual shortcomings of multimodal
  {LLMs}.
\newblock In {\em 2024 IEEE/CVF Conference on Computer Vision and Pattern
  Recognition (CVPR)}, pages 9568--9578. IEEE, 2024.

\bibitem[\protect\citeauthoryear{Zhai \bgroup \em et al.\egroup
  }{2023}]{siglip}
Xiaohua Zhai, Basil Mustafa, Alexander Kolesnikov, and Lucas Beyer.
\newblock Sigmoid loss for language image pre-training.
\newblock In {\em 2023 IEEE/CVF International Conference on Computer Vision
  (ICCV)}, pages 11941--11952. IEEE, 2023.

\bibitem[\protect\citeauthoryear{Zhang \bgroup \em et al.\egroup
  }{2023}]{controlnet}
Lvmin Zhang, Anyi Rao, and Maneesh Agrawala.
\newblock Adding conditional control to text-to-image diffusion models.
\newblock In {\em 2023 IEEE/CVF International Conference on Computer Vision
  (ICCV)}, pages 3813--3824. IEEE, 2023.

\bibitem[\protect\citeauthoryear{Zhang \bgroup \em et al.\egroup
  }{2026}]{pathor1}
Wenchuan Zhang, Penghao Zhang, Jingru Guo, Tao Cheng, Jie Chen, Shuwan Zhang,
  Zhang Zhang, Yuhao Yi, and Hong Bu.
\newblock {Patho-R1}: A multimodal reinforcement learning-based pathology
  expert reasoner.
\newblock In {\em Proceedings of the AAAI Conference on Artificial
  Intelligence}, volume~40, pages 28418--28426, 2026.

\bibitem[\protect\citeauthoryear{Zheng \bgroup \em et al.\egroup
  }{2024}]{zheng2024large}
Chujie Zheng, Hao Zhou, Fandong Meng, Jie Zhou, and Minlie Huang.
\newblock Large language models are not robust multiple choice selectors.
\newblock In {\em International Conference on Learning Representations}, volume
  2024, pages 19426--19454, 2024.

\bibitem[\protect\citeauthoryear{Zhu \bgroup \em et al.\egroup
  }{2026}]{digepath}
Lianghui Zhu, Xitong Ling, Minxi Ouyang, Xiaoping Liu, Tian Guan, Mingxi Fu,
  Maomao Zeng, Zhiqiang Cheng, Fanglei Fu, Qiang Huang, et~al.
\newblock Subspecialty-specific foundation model for intelligent
  gastrointestinal pathology.
\newblock {\em npj Digital Medicine}, 2026.

\bibitem[\protect\citeauthoryear{Zimmermann \bgroup \em et al.\egroup
  }{2024}]{virchow2}
Eric Zimmermann, Eugene Vorontsov, Julian Viret, Adam Casson, Michal
  Zelechowski, George Shaikovski, Neil Tenenholtz, James Hall, David Klimstra,
  Razik Yousfi, et~al.
\newblock Virchow2: Scaling self-supervised mixed magnification models in
  pathology.
\newblock {\em arXiv preprint arXiv:2408.00738}, 2024.

\end{thebibliography}
}

\FloatBarrier
\onecolumn
\appendix
\setcounter{table}{0}
\setcounter{figure}{0}
\renewcommand{\thetable}{S\arabic{table}}
\renewcommand{\thefigure}{S\arabic{figure}}

\begin{center}
{\LARGE\bfseries Technical Appendix\par}
\vspace{6pt}
\end{center}

\section{Per-Seed Stability and Complete Paired Cluster-Bootstrap Significance}
Tables~\ref{tab:appendix_seeds} and~\ref{tab:appendix_ci} report the complete per-seed held-out test ledger and paired cluster-bootstrap significance tests ($N = 6{,}211$ ROIs across six datasets and 37 classes), including $2\times 2$ orthogonal contrasts over Native PathJev and controlled extensions (C1 and C3). Across independent training seeds~3, 4, and~5, BridgeJEV maintains tight stability in Mean Balanced Accuracy (67.67\%--68.14\%; three-seed mean 67.93$\pm$0.24\%), Macro-F1 (65.72\%--65.92\%), and BF16 flip rate (0.10\%--0.31\%; three-seed mean 0.21$\pm$0.11\%), while its three-seed logit ensemble reaches 68.17\% Mean BA and 0.14\% flips.

\begin{table}[!ht]
\centering
\fontsize{9}{10.4}\selectfont
\setlength{\tabcolsep}{1.0pt}
\renewcommand{\arraystretch}{1.18}
\begin{tabularx}{\textwidth}{@{}Xccccccccccc@{}}
\toprule
 & & \multicolumn{4}{c}{Aggregate Metrics (\%)} & \multicolumn{6}{c}{Per-Dataset Balanced Accuracy (\%)} \\
\cmidrule(lr){3-6} \cmidrule(lr){7-12}
Model & \# & Mean BA & Macro-F1 & Min Rec. & Flip $\downarrow$ & BCSS & BreakHis-8 & HunCRC & LC25000 & SICAPv2 & UniToPatho \\
\midrule
BridgeJEV (Seed 3) & 1 & 68.14 & 65.92 & 45.13 & 0.23 & 86.14 & 33.37 & 48.82 & 99.75 & 86.00 & 54.75 \\
BridgeJEV (Seed 4) & 1 & 67.67 & 65.72 & 43.32 & 0.31 & 84.66 & 35.91 & 45.86 & 99.38 & 84.75 & 55.43 \\
BridgeJEV (Seed 5) & 1 & 67.98 & 65.85 & 45.74 & 0.10 & 86.49 & 34.70 & 49.09 & 99.88 & 82.88 & 54.82 \\
\midrule
\rowcolor{bridgebg} \textbf{BridgeJEV (3-Seed Mean)} & 1 & \textbf{67.93}{\scriptsize$\pm$0.24} & \textbf{65.83}{\scriptsize$\pm$0.10} & \textbf{44.73}{\scriptsize$\pm$1.26} & \textbf{0.21}{\scriptsize$\pm$0.11} & 85.76 & 34.66 & 47.92 & 99.67 & 84.54 & 55.00 \\
\rowcolor{bridgebg} \textbf{BridgeJEV (3-Seed Ensemble)} & 3 & \textbf{68.17} & \textbf{65.86} & \textbf{43.88} & \textbf{0.14} & 85.37 & 33.91 & 48.79 & 99.63 & 85.50 & 55.82 \\
\bottomrule
\end{tabularx}
\caption{Per-Seed Held-Out Test Performance of BridgeJEV Across Three Independent Training Seeds ($N = 6{,}211$ ROIs, 37 Classes).}
\label{tab:appendix_seeds}
\end{table}

\vspace{6pt}
\begin{table}[!ht]
\centering
\fontsize{9}{10.4}\selectfont
\setlength{\tabcolsep}{4.0pt}
\renewcommand{\arraystretch}{1.15}
\begin{tabularx}{\textwidth}{@{}Xcccc@{}}
\toprule
Paired Comparison (Model A vs.\ Model B) & A / B BA (\%) & $\Delta$ (pp) & 95\% CI (pp) & $P(\Delta > 0)$ \\
\midrule
BridgeJEV (Seed 3) vs.\ Native PathJev (Causal, no Bridge) & 68.14 / 64.41 & \textcolor{gainblue}{\textbf{+3.73$^{\ast}$}} & \textcolor{gainblue}{\textbf{[+1.69, +7.21]}} & 0.9995 \\
w/o PathoBridge vs.\ Native PathJev (Isolation only) & 65.28 / 64.41 & +0.87 & [$-$0.26, +2.73] & 0.9325 \\
Causal + PathoBridge vs.\ Native PathJev (Bridge under Causal) & 65.06 / 64.41 & +0.65 & [$-$1.53, +3.80] & 0.7955 \\
BridgeJEV (Seed 3) vs.\ w/o PathoBridge (Bridge under Isolation) & 68.14 / 65.28 & \textcolor{gainblue}{\textbf{+2.86$^{\ast}$}} & \textcolor{gainblue}{\textbf{[+0.32, +6.05]}} & 0.9860 \\
BridgeJEV (Seed 3) vs.\ Causal Attention + PathoBridge (Isolation with Bridge) & 68.14 / 65.06 & \textcolor{gainblue}{\textbf{+3.08$^{\ast}$}} & \textcolor{gainblue}{\textbf{[+0.83, +5.56]}} & 0.9960 \\
$2\times 2$ Interaction: (Bridge under Iso.) $-$ (Bridge under Causal) & +2.86 / +0.65 & +2.21 & [$-$0.76, +4.74] & 0.9255 \\
BridgeJEV (Seed 3) vs.\ Independent Head (Set-Head effect) & 68.14 / 67.42 & +0.72 & [$-$0.31, +1.78] & 0.8975 \\
\midrule
BridgeJEV (Seed 3) vs.\ MedGemma-4B + LoRA (AR SFT) & 68.14 / 64.04 & \textcolor{gainblue}{\textbf{+4.10$^{\ast}$}} & \textcolor{gainblue}{\textbf{[+1.24, +6.71]}} & 0.9985 \\
BridgeJEV (Seed 3) vs.\ Patho-R1-7B + LoRA (AR SFT) & 68.14 / 62.59 & \textcolor{gainblue}{\textbf{+5.55$^{\ast}$}} & \textcolor{gainblue}{\textbf{[+3.79, +8.54]}} & 1.0000 \\
AR-SFT + PathoBridge (C1) vs.\ MedGemma-4B AR SFT (Cross-Paradigm) & 68.49 / 64.04 & \textcolor{gainblue}{\textbf{+4.45$^{\ast}$}} & \textcolor{gainblue}{\textbf{[+2.44, +6.76]}} & 1.0000 \\
BridgeJEV (Seed 3) vs.\ AR-SFT + PathoBridge (C1) & 68.14 / 68.49 & $-$0.35 & [$-$2.00, +0.83] & 0.2620 \\
BridgeJEV (Zero-Init) vs.\ Random-Init PathoBridge (C3) & 68.14 / 68.80 & $-$0.66 & [$-$3.10, +1.98] & 0.3230 \\
Random-Init PathoBridge (C3) vs.\ w/o PathoBridge & 68.80 / 65.28 & \textcolor{gainblue}{\textbf{+3.52$^{\ast}$}} & \textcolor{gainblue}{\textbf{[+0.79, +6.78]}} & 0.9950 \\
\midrule
BridgeJEV (Seed 3) vs.\ Virchow2 + LoRA (6 Specialists) & 68.14 / 67.36 & +0.78 & [$-$1.07, +3.03] & 0.7865 \\
BridgeJEV (3-Seed Mean) vs.\ Virchow2 + LoRA (6 Specialists) & 67.93 / 67.36 & +0.57 & [$-$1.18, +2.42] & 0.7540 \\
BridgeJEV (3-Seed Mean) vs.\ Virchow2+SigLIP (6-Head Probe) & 67.93 / 68.91 & $-$0.98 & [$-$2.85, +1.40] & 0.2705 \\
\bottomrule
\end{tabularx}
\par\vspace{3pt}
\begin{minipage}{\textwidth}{\fontsize{9}{10.1}\selectfont \textit{Notes:} $^{{\ast}}$(\textcolor{gainblue}{\textbf{bold blue}}) denotes unadjusted 95\% CIs strictly above 0. Because rare subtypes in BreakHis-8 (18 test clusters) and HunCRC (40 test clusters) span few clusters, at least one class is absent in 90.25\% (1,805/2,000) of BreakHis-8 draws and 42.05\% (841/2,000) of HunCRC draws; per-draw BA averages recall over classes present in each draw while point estimates average over all $K$ classes.}\end{minipage}
\caption{Complete Paired Cluster-Bootstrap Significance Analysis on the Held-Out Test Set ($N = 6{,}211$, $B = 2{,}000$ Stratified Cluster Resamples over Dataset-Scoped Grouping Units), Including $2\times 2$ Orthogonal and Controlled Comparisons.}
\label{tab:appendix_ci}
\end{table}

\FloatBarrier
\clearpage

\section{Complete Six-Dataset Per-Dataset Ablation and Controlled Ledger}
Table~\ref{tab:appendix_ablation_ds} provides the complete six-dataset Balanced Accuracy, aggregate Macro-F1, Min-Class Recall, and two-order flip rates across unified VLM baselines, $2\times 2$ ablations, and controlled extensions (C1--C3) on the held-out test set ($N = 6{,}211$), along with exact per-dataset deltas relative to matched-seed BridgeJEV.

\begin{table}[!ht]
\centering
\fontsize{9}{10.4}\selectfont
\setlength{\tabcolsep}{1.0pt}
\renewcommand{\arraystretch}{1.16}
\begin{tabularx}{\textwidth}{@{}Xcccccccccc@{}}
\toprule
 & \multicolumn{4}{c}{Aggregate Metrics (\%)} & \multicolumn{6}{c}{Per-Dataset Balanced Accuracy (\%)} \\
\cmidrule(lr){2-5} \cmidrule(lr){6-11}
Unified Variant / Contrast & Mean BA & Macro-F1 & Min Rec. & Flip $\downarrow$ & BCSS & BreakHis-8 & HunCRC & LC25000 & SICAPv2 & UniToPatho \\
\midrule
Patho-R1-7B + LoRA (AR SFT) & 62.59 & 60.33 & 43.44 & 20.45 & 86.22 & 31.59 & 42.96 & 96.50 & 72.00 & 46.26 \\
MedGemma-4B + LoRA (AR SFT) & 64.04 & 62.64 & 43.32 & 5.46 & 80.77 & 28.34 & 48.07 & 98.75 & 82.88 & 45.44 \\
AR-SFT + PathoBridge (C1) & 68.49 & 66.39 & 44.14 & 4.35 & 85.16 & 36.08 & 50.19 & 99.63 & 85.25 & 54.63 \\
Native PathJev (C2, no Bridge) & 64.41 & 61.42 & 46.41 & 8.98 & 85.32 & 27.99 & 47.05 & 97.25 & 83.75 & 45.08 \\
w/o PathoBridge (Iso-Attn) & 65.28 & 64.05 & 44.82 & 0.31 & 86.01 & 28.40 & 50.04 & 98.25 & 82.38 & 46.61 \\
Causal Attention + PathoBridge & 65.06 & 61.75 & 40.27 & 26.89 & 79.73 & 34.46 & 48.27 & 99.12 & 79.00 & 49.76 \\
Independent Head + PathoBridge & 67.42 & 65.15 & 42.99 & 0.13 & 83.35 & 36.81 & 48.31 & 99.75 & 84.50 & 51.82 \\
Random-Init PathoBridge (C3) & 68.80 & 66.18 & 43.41 & 0.61 & 85.24 & 35.99 & 49.81 & 99.63 & 84.25 & 57.85 \\
\rowcolor{bridgebg} \textbf{BridgeJEV (Full, Seed 3)} & \textbf{68.14} & \textbf{65.92} & \textbf{45.13} & \textbf{0.23} & 86.14 & 33.37 & 48.82 & 99.75 & 86.00 & 54.75 \\
\rowcolor{bridgebg} \textbf{BridgeJEV (3-Seed Mean)} & \textbf{67.93}{\scriptsize$\pm$0.24} & \textbf{65.83}{\scriptsize$\pm$0.10} & \textbf{44.73}{\scriptsize$\pm$1.26} & \textbf{0.21}{\scriptsize$\pm$0.11} & 85.76 & 34.66 & 47.92 & 99.67 & 84.54 & 55.00 \\
\midrule
\multicolumn{11}{@{}l}{\textit{\textcolor{refgray}{Per-Dataset Balanced Accuracy and Aggregate Deltas (pp, BridgeJEV Seed 3 Minus Baseline/Ablation)}}} \\
$\Delta$ vs.\ Native PathJev ($2\times 2$ gain) & +3.73 & +4.50 & $-$1.28 & -- & +0.82 & +5.38 & +1.77 & +2.50 & +2.25 & +9.67 \\
$\Delta$ vs.\ w/o PathoBridge & +2.86 & +1.87 & +0.31 & -- & +0.13 & +4.97 & $-$1.22 & +1.50 & +3.62 & +8.14 \\
$\Delta$ vs.\ Causal + PathoBridge & +3.08 & +4.17 & +4.86 & -- & +6.41 & $-$1.09 & +0.55 & +0.63 & +7.00 & +4.99 \\
$\Delta$ vs.\ Independent Head & +0.72 & +0.77 & +2.14 & -- & +2.79 & $-$3.44 & +0.51 & +0.00 & +1.50 & +2.93 \\
$\Delta$ vs.\ MedGemma-4B AR SFT & +4.10 & +3.28 & +1.81 & -- & +5.37 & +5.03 & +0.75 & +1.00 & +3.12 & +9.31 \\
$\Delta$ vs.\ Patho-R1-7B AR SFT & +5.55 & +5.59 & +1.69 & -- & $-$0.08 & +1.78 & +5.86 & +3.25 & +14.00 & +8.49 \\
\bottomrule
\end{tabularx}
\par\vspace{3pt}
\begin{minipage}{\textwidth}{\fontsize{9}{10.1}\selectfont \textit{Notes:} All single-seed rows use matched default seed~3. Per-dataset Min-Class Recall delta of BridgeJEV over Independent Head (+2.14\,pp mean): BCSS +7.69\,pp, BreakHis-8 +0.00\,pp, HunCRC +3.96\,pp, LC25000 +0.00\,pp, SICAPv2 $-$1.50\,pp, UniToPatho +2.66\,pp (BreakHis-8 phyllodes tumor remains 0.00\% across all MedGemma-based arms, and 8.00\% for Patho-R1-7B).}\end{minipage}
\caption{Complete Per-Dataset Held-Out Test Breakdown for Unified VLMs, $2\times 2$ Ablations, and Controlled Extensions ($N = 6{,}211$ ROIs). Bottom Rows Report Per-Dataset Balanced Accuracy Deltas (pp, BridgeJEV Seed~3 Minus Variant).}
\label{tab:appendix_ablation_ds}
\end{table}

\FloatBarrier
\clearpage

\section{Post-Hoc Temperature Calibration and Residual Flip-Margin Analysis}
Unregularized cross-entropy training over 600--800 steps sharpens raw logit magnitudes relative to early step-200 checkpoints. Table~\ref{tab:appendix_calibration} fits one positive scalar temperature $T_{\mathrm{val}}$ strictly on the 660-ROI validation set by minimizing macro NLL (zero test access) and evaluates test macro NLL, Brier score, and 15-bin Expected Calibration Error (ECE). Dividing logits by $T_{\mathrm{val}} > 0$ preserves all top-1 predictions and flip rates while lowering BridgeJEV's test NLL to 0.904 on matched seed~3 (0.903 on seed~4; three-seed mean 0.911; ensemble 0.887), Brier score to 0.435, and 15-bin ECE from 22.08\% to 11.06\%---the lowest calibrated NLL among all unified VLMs on matched seed~3. Rightmost columns confirm that 100\% of BF16 flips across all three BridgeJEV seeds (39 flips across 18,633 test evaluations) satisfy $\Delta z < 0.07$ (seed~3 median 0.017 vs.\ 3.740 on non-flipped ROIs), consistent with exact 0/6,211 flips in strict IEEE FP32.

\begin{table}[!ht]
\centering
\fontsize{9}{10.4}\selectfont
\setlength{\tabcolsep}{2.0pt}
\renewcommand{\arraystretch}{1.16}
\begin{tabularx}{\textwidth}{@{}Xcccccccccc@{}}
\toprule
 & & & \multicolumn{2}{c}{Macro NLL $\downarrow$} & \multicolumn{2}{c}{Macro Brier $\downarrow$} & \multicolumn{2}{c}{15-Bin ECE (\%) $\downarrow$} & \multicolumn{2}{c}{Top-1/Top-2 $\Delta z$ Med.\,[Max]} \\
\cmidrule(lr){4-5} \cmidrule(lr){6-7} \cmidrule(lr){8-9} \cmidrule(lr){10-11}
Model & Step & $T_{\mathrm{val}}$ & Raw & Val-$T$ & Raw & Val-$T$ & Raw & Val-$T$ & Flipped ($n$) & Non-Flip \\
\midrule
\textit{Uniform Random Guess} & -- & -- & 1.779 & -- & 0.825 & -- & -- & -- & -- & -- \\
\midrule
Patho-R1-7B + LoRA (AR SFT) & 200 & 1.26 & 1.072 & 1.044 & 0.496 & 0.490 & 7.94 & 7.42 & 0.250\,[2.62]\,(1270) & 1.12 \\
MedGemma-4B + LoRA (AR SFT) & 800 & 2.65 & 1.611 & 1.029 & 0.564 & 0.480 & 23.30 & 14.60 & 0.375\,[3.00]\,(339) & 3.50 \\
AR-SFT + PathoBridge (C1) & 800 & 2.46 & 1.467 & 0.914 & 0.510 & \textbf{0.428} & 21.86 & 11.17 & -- & -- \\
Native PathJev (C2) & 400 & 1.79 & 1.181 & 1.035 & 0.507 & 0.477 & 14.73 & 12.06 & -- & -- \\
Causal Attention + PathoBridge & 200 & 1.26 & 0.994 & 0.958 & 0.476 & 0.465 & 9.61 & 8.18 & 0.244\,[2.58]\,(1670) & 1.72 \\
w/o PathoBridge (Iso-Attn) & 600 & 2.71 & 1.568 & 1.031 & 0.536 & 0.481 & 19.83 & 14.63 & 0.028\,[0.11]\,(19) & 2.56 \\
Independent Head + PathoBridge & 800 & 2.68 & 1.569 & 0.938 & 0.517 & 0.438 & 21.89 & 11.12 & 0.009\,[0.05]\,(8) & 3.59 \\
Random-Init PathoBridge (C3) & 400 & 1.62 & 1.095 & 0.965 & 0.461 & 0.451 & 13.53 & 14.56 & -- & -- \\
\rowcolor{bridgebg} \textbf{BridgeJEV (Seed 3)} & 800 & 2.90 & 1.597 & 0.904 & 0.521 & 0.435 & 22.08 & 11.06 & 0.017\,[0.06]\,(14) & 3.74 \\
BridgeJEV (Seed 4) & 600 & 1.82 & 1.131 & \textbf{0.903} & 0.471 & 0.435 & 15.63 & 11.84 & 0.026\,[0.07]\,(19) & 1.99 \\
BridgeJEV (Seed 5) & 800 & 2.75 & 1.526 & 0.924 & 0.509 & 0.442 & 20.59 & 12.40 & 0.019\,[0.06]\,(6) & 3.18 \\
\midrule
\rowcolor{bridgebg} \textbf{BridgeJEV (3-Seed Mean)} & -- & 2.49 & 1.418 & 0.911 & 0.501 & 0.437 & 19.43 & 11.77 & -- & -- \\
\rowcolor{bridgebg} \textbf{BridgeJEV (3-Seed Ensemble)} & -- & 2.40 & 1.341 & 0.887 & 0.492 & 0.429 & 19.59 & 11.06 & -- & -- \\
\bottomrule
\end{tabularx}
\par\vspace{3pt}
\begin{minipage}{\textwidth}{\fontsize{9}{10.1}\selectfont \textit{Notes:} Step is the validation-selected checkpoint. $T_{\mathrm{val}}$ minimizes macro NLL on the 660-ROI validation set without accessing test labels and leaves top-1 accuracy and flip rates strictly unchanged. \textbf{Bold} marks the lowest single-model Val-$T$ NLL and Val-$T$ Brier score. Across all three BridgeJEV seeds (39 total flips across 18,633 test evaluations), 100\% of flipped ROIs satisfy $\Delta z < 0.07$ (seed~3 median 0.017 vs.\ 3.740 on non-flipped ROIs), confirming near-tie BF16 numerical boundary crossings (verified as 0/6,211 flips in strict IEEE FP32).}\end{minipage}
\caption{Post-Hoc Validation Temperature Scaling ($N_{\mathrm{val}}=660 \to N_{\mathrm{test}}=6{,}211$) and Forward Top-1/Top-2 Logit-Margin ($\Delta z$) Diagnostics on Flipped vs.\ Non-Flipped Test ROIs.}
\label{tab:appendix_calibration}
\end{table}

\FloatBarrier
\clearpage

\section{Frozen Vision Probe Ceiling and BreakHis Stem-Exclusion Sensitivity}
Table~\ref{tab:appendix_vision_probe} compares matched frozen linear probes on the 660-ROI validation set: frozen Virchow2 (68.25\% Mean BA) outperforms MedGemma's frozen MedSigLIP tower (60.14\% Mean BA) by +8.11\,pp overall (+18.75\,pp on UniToPatho). Table~\ref{tab:appendix_bh_sensitivity} audits held-out test sensitivity after excluding all 97 BreakHis test ROIs from slide stem 14-16184 without retraining ($N = 6{,}211 \to 6{,}114$; stem 14-22549 has zero test ROIs): BridgeJEV preserves its top rank among all standard baselines (67.62$\pm$0.18\% three-seed mean vs.\ 66.98\% Virchow2+LoRA) and statistically significant gains over autoregressive and causal baselines.

\begin{table}[!ht]
\centering
\fontsize{9}{10.4}\selectfont
\setlength{\tabcolsep}{2.4pt}
\renewcommand{\arraystretch}{1.18}
\begin{tabularx}{\textwidth}{@{}Xcccccccccc@{}}
\toprule
 & & \multicolumn{3}{c}{Validation Aggregate (\%)} & \multicolumn{6}{c}{Per-Dataset Validation BA (\%)} \\
\cmidrule(lr){3-5} \cmidrule(lr){6-11}
Frozen Vision Representation & Dim. & Mean BA & Macro-F1 & Min Rec. & BCSS & BreakHis-8 & HunCRC & LC25000 & SICAPv2 & UniToPatho \\
\midrule
MedGemma MedSigLIP (Frozen, 896\,px) & 1152 & 60.14 & 56.90 & 31.02 & 81.90 & 37.50 & 44.44 & 97.00 & 63.54 & 36.46 \\
Virchow2 (Frozen, 224\,px) & 2560 & 68.25 & 64.72 & 34.23 & 89.52 & 45.31 & 56.94 & 100.00 & 62.50 & 55.21 \\
\rowcolor{diagbg} Virchow2 + MedSigLIP (Concat, Frozen) & 3712 & 68.38 & 64.94 & 34.23 & 89.52 & 46.09 & 56.94 & 100.00 & 62.50 & 55.21 \\
\midrule
$\Delta$ (Virchow2 $-$ MedSigLIP, pp) & -- & \textcolor{gainblue}{\textbf{+8.11}} & +7.82 & +3.21 & +7.62 & +7.81 & +12.50 & +3.00 & $-$1.04 & +18.75 \\
\bottomrule
\end{tabularx}
\par\vspace{3pt}
\begin{minipage}{\textwidth}{\fontsize{9}{10.1}\selectfont \textit{Notes:} Both encoders use identical uncropped bicubic resizing matching BridgeJEV (896$\times$896 for MedGemma's MedSigLIP vision tower; 224$\times$224 for Virchow2 $[\mathrm{CLS} \,\|\, \text{patch-mean}]$) and L2-regularized balanced logistic regression ($C \in \{0.01, 0.1, 1, 10\}$). Frozen Virchow2 exceeds frozen MedSigLIP by +8.11\,pp Mean BA (+18.75\,pp on UniToPatho), directly motivating pathology vision bridging.}\end{minipage}
\caption{Matched Frozen Vision-Tower Linear Probes on the Validation Set ($N_{\mathrm{val}} = 660$, Fitted on 600 Stratified Balanced Training ROIs per Dataset; Zero LLM Parameters).}
\label{tab:appendix_vision_probe}
\end{table}

\vspace{6pt}
\begin{table}[!ht]
\centering
\fontsize{9}{10.4}\selectfont
\setlength{\tabcolsep}{2.4pt}
\renewcommand{\arraystretch}{1.17}
\begin{tabularx}{\textwidth}{@{}Xccccccc@{}}
\toprule
 & \multicolumn{3}{c}{BreakHis-8 BA (\%)} & \multicolumn{3}{c}{6-Dataset Mean BA (\%)} & \\
\cmidrule(lr){2-4} \cmidrule(lr){5-7}
Model & Orig. & Clean & $\Delta_{\mathrm{BH}}$ & Orig. & Clean & $\Delta_{\mathrm{Mean}}$ & Clean $\Delta$ BA vs.\ BridgeJEV [95\% CI] \\
\midrule
CONCH (Linear Probe, 6 heads) & 26.32 & 25.23 & $-$1.09 & 65.24 & 65.06 & $-$0.18 & -- \\
Virchow2 (Frozen Linear, 6 heads) & 31.33 & 28.76 & $-$2.57 & 66.83 & 66.41 & $-$0.42 & -- \\
Virchow2 + LoRA (6 specialists) & 30.98 & 28.72 & $-$2.26 & 67.36 & 66.98 & $-$0.38 & +0.64 [$-$1.11, +2.50]$^{\ddagger}$ \\
Patho-R1-7B + LoRA (AR SFT) & 31.59 & 29.65 & $-$1.94 & 62.59 & 62.27 & $-$0.32 & \textcolor{gainblue}{\textbf{+5.39$^{\ast}$}} [+3.72, +8.44] \\
MedGemma-4B + LoRA (AR SFT) & 28.34 & 33.08 & +4.74 & 64.04 & 64.83 & +0.79 & \textcolor{gainblue}{\textbf{+2.83$^{\ast}$}} [+0.64, +6.23] \\
w/o PathoBridge (Iso-Attn) & 28.40 & 32.41 & +4.01 & 65.28 & 65.95 & +0.67 & +1.71 [$-$0.39, +5.64] \\
Causal Attention + PathoBridge & 34.46 & 35.67 & +1.21 & 65.06 & 65.26 & +0.20 & \textcolor{gainblue}{\textbf{+2.40$^{\ast}$}} [+0.34, +5.45] \\
Independent Head + PathoBridge & 36.81 & 33.91 & $-$2.90 & 67.42 & 66.94 & $-$0.48 & +0.72 [$-$0.27, +1.77] \\
\rowcolor{bridgebg} \textbf{BridgeJEV (Seed 3)} & 33.37 & 30.50 & $-$2.87 & 68.14 & 67.66 & $-$0.48 & Ref. \\
\rowcolor{bridgebg} \textbf{BridgeJEV (3-Seed Mean)} & 34.66 & 32.82 & $-$1.84 & 67.93 & 67.62 & $-$0.31 & Ref. \\
\rowcolor{bridgebg} \textbf{BridgeJEV (3-Seed Ensemble)} & 33.91 & 31.08 & $-$2.83 & 68.17 & 67.70 & $-$0.47 & Ref. \\
\midrule
\rowcolor{diagbg} \textit{Virchow2+SigLIP (6-Head Probe)} & 35.83 & 31.94 & $-$3.89 & 68.91 & 68.27 & $-$0.64 & $-$0.65 [$-$2.65, +1.81]$^{\ddagger}$ \\
\bottomrule
\end{tabularx}
\par\vspace{3pt}
\begin{minipage}{\textwidth}{\fontsize{9}{10.1}\selectfont \textit{Notes:} Slide stem 14-22549 appears only in training/validation (0 test ROIs). Removing all 97 test ROIs of stem 14-16184 (tubular adenoma) leaves 53 disjoint TA test ROIs (all from slide group 14-15275) within 17 remaining BreakHis-8 test slide groups (phyllodes tumor's 150 test ROIs likewise come from one group, 14-22704) and preserves the full paradigm ranking: BridgeJEV remains first among all standard baselines and retains statistically significant gains ($^{\ast}$) over MedGemma-4B AR SFT, Patho-R1-7B AR SFT, and Causal Attention + PathoBridge ($^{\ddagger}$ compares BridgeJEV 3-seed mean). Across the five non-BreakHis benchmarks, PathoBridge adds +2.43\,pp (+8.14\,pp on UniToPatho, +3.62\,pp on SICAPv2).}\end{minipage}
\caption{Zero-Retraining Sensitivity Audit Excluding BreakHis Slide Stem 14-16184 (97 Test ROIs Removed; BreakHis-8 $933 \to 836$, Total Held-Out Test $6{,}211 \to 6,114$).}
\label{tab:appendix_bh_sensitivity}
\end{table}

\FloatBarrier
\clearpage

\section{Prompt Templates, Diagnostic Taxonomies, and Hyperparameter Ledger}
Table~\ref{tab:appendix_hyperparams} lists optimization hyperparameters, preprocessing, and validation-selected checkpoints across all modeling paradigms and controlled arms. In BridgeJEV and Jev ablations, each sample is formatted inside the backbone chat template (without generation prompt or option letters) as \emph{``H\&E histopathology''}, a blank line, \emph{``Q1: $\langle\text{instruction}\rangle$''}, $K$ candidate lines \emph{``- $\langle c_k\rangle\;\rangle$''} (key marker $\rangle$, ID 241287 yielding $\mathbf{h}_k$), and a trailing summary marker line \qmark\ (ID 244193 yielding $\mathbf{h}_{\qsub}$), trained with unweighted $K$-way cross-entropy under uniform random candidate permutations. Matched AR SFT baselines format lettered multiple-choice prompts (\emph{``H\&E histopathology''}, \emph{``$\langle\text{instruction}\rangle$''}, \emph{``Options: A. $\langle c_1\rangle$ \dots''}, \emph{``Answer with the single option letter only.''}) with generation prompt enabled, supervising next-token cross-entropy strictly on the answer-letter token and evaluating via exact softmax over the $K$ candidate letter logits in one prefill pass. Per-dataset instructions and exact 37 candidate descriptions are:
\begin{itemize}\setlength{\itemsep}{1pt}\setlength{\parskip}{0pt}
    \item \textbf{BCSS ($K=5$):} \emph{``Which annotated tissue component occupies the largest area in this crop?''} --- Tumor; Stroma; Lymphocytic infiltrate; Necrosis or debris; Fat.
    \item \textbf{BreakHis-8 ($K=8$):} \emph{``Which histopathological breast tumor subtype matches this image?''} --- Adenosis; Fibroadenoma; Phyllodes tumor; Tubular adenoma; Ductal carcinoma; Lobular carcinoma; Mucinous carcinoma; Papillary carcinoma.
    \item \textbf{HunCRC ($K=9$):} \emph{``Which annotated colorectal tissue category matches this image?''} --- Normal; Inflammation; Adenocarcinoma; Low-grade dysplasia; High-grade dysplasia; Suspicious for invasion; Resection edge; Tumor necrosis; Artifact.
    \item \textbf{LC25000 ($K=5$):} \emph{``Which lung or colon histopathological category matches this image?''} --- Benign lung tissue; Lung adenocarcinoma; Lung squamous cell carcinoma; Benign colonic tissue; Colon adenocarcinoma.
    \item \textbf{SICAPv2 ($K=4$):} \emph{``Which prostate histopathology or Gleason grade category matches this image?''} --- Non-cancerous prostate tissue; Gleason grade 3 prostate adenocarcinoma; Gleason grade 4 prostate adenocarcinoma; Gleason grade 5 prostate adenocarcinoma.
    \item \textbf{UniToPatho ($K=6$):} \emph{``Which colorectal tissue or polyp category matches this image?''} --- Normal tissue; Hyperplastic polyp; Tubular adenoma with low-grade dysplasia; Tubular adenoma with high-grade dysplasia; Tubulovillous adenoma with low-grade dysplasia; Tubulovillous adenoma with high-grade dysplasia.
\end{itemize}

\begin{table}[!ht]
\centering
\fontsize{9}{10.4}\selectfont
\setlength{\tabcolsep}{2.4pt}
\renewcommand{\arraystretch}{1.16}
\begin{tabularx}{\textwidth}{@{}lXlccc@{}}
\toprule
Model / Family & Tuned Modules \& Objective & Image Input & Budget & Peak LR & Val Selection (BA) \\
\midrule
CONCH / PathoCLIP-B (ZS) & Frozen dual towers; cosine caption match & Native 224/448\,px & 0 steps & -- & Prompt template \\
CONCH / PathoCLIP-B (LP) & 6 balanced L2 logistic heads ($C \in [10^{-2}, 10^2]$) & Native 224/448\,px & Full train & L-BFGS & Per-ds Val BA \\
UNI / Digepath / Virchow2 (LP) & 6 balanced L2 logistic heads ($C \in [10^{-2}, 10^2]$) & 224\,px resize+crop & Full train & L-BFGS & Per-ds Val BA \\
UNI / Digepath / Virchow2 (LoRA) & 6 ViT LoRA ($r\!=\!16,\alpha\!=\!16$) + linear heads; CE & 224\,px crop + flips & 5 ep/ds & $2{\times}10^{-5}$ / $10^{-4}$ & Per-ds epoch 0--5 \\
Virchow2+SigLIP (Concat LP) & 6 balanced L2 logistic heads ($C \in [10^{-2}, 10^1]$) & 224 + 896\,px bicubic & 600 ROIs/ds & L-BFGS & Per-ds Val BA (68.38\%) \\
\midrule
Patho-R1-7B + LoRA (AR SFT) & All-linear LoRA ($r\!=\!16,\alpha\!=\!32$); letter-token CE & 448\,px bicubic + $D_4$ & 800 steps & $2{\times}10^{-4}$ & Step 200 (65.00\%) \\
MedGemma-4B + LoRA (AR SFT) & All-linear LoRA ($r\!=\!16,\alpha\!=\!32$); letter-token CE & 896\,px bicubic + $D_4$ & 800 steps & $2{\times}10^{-4}$ & Step 800 (64.78\%) \\
AR-SFT + PathoBridge (C1) & LoRA ($r\!=\!16,\alpha\!=\!32$) + PathoBridge; letter-token CE & 896 + 224\,px + $D_4$ & 800 steps & $2{\times}10^{-4}$ / $5{\times}10^{-4}$ & Step 800 (70.88\%) \\
Native PathJev (C2, Seed 3) & LoRA ($r\!=\!16,\alpha\!=\!16$) + MedJevHead; causal $K$-way CE & 896\,px bicubic + $D_4$ & 800 steps & $2{\times}10^{-4}$ / $5{\times}10^{-4}$ & Step 400 (64.47\%) \\
w/o PathoBridge (Seed 3) & LoRA ($r\!=\!16,\alpha\!=\!16$) + MedJevHead; isolated CE & 896\,px bicubic + $D_4$ & 800 steps & $2{\times}10^{-4}$ / $5{\times}10^{-4}$ & Step 600 (63.66\%) \\
Causal Attention + PathoBridge (s3) & LoRA + PathoBridge + MedJevHead; causal CE & 896 + 224\,px + $D_4$ & 800 steps & $2{\times}10^{-4}$ / $5{\times}10^{-4}$ & Step 200 (69.91\%) \\
Independent Head (Seed 3) & LoRA + PathoBridge + scalar head; isolated CE & 896 + 224\,px + $D_4$ & 800 steps & $2{\times}10^{-4}$ / $5{\times}10^{-4}$ & Step 800 (70.62\%) \\
Random-Init Bridge (C3, Seed 3) & LoRA + random-init PathoBridge + MedJevHead; CE & 896 + 224\,px + $D_4$ & 800 steps & $2{\times}10^{-4}$ / $5{\times}10^{-4}$ & Step 400 (70.91\%) \\
\rowcolor{bridgebg} \textbf{BridgeJEV (Seed 3)} & LoRA + zero-init PathoBridge + MedJevHead; CE & 896 + 224\,px + $D_4$ & 800 steps & $2{\times}10^{-4}$ / $5{\times}10^{-4}$ & Step 800 (72.00\%) \\
\rowcolor{bridgebg} BridgeJEV (Seeds 4 / 5) & Identical architecture, independent RNG seeds & 896 + 224\,px + $D_4$ & 800 steps & $2{\times}10^{-4}$ / $5{\times}10^{-4}$ & Steps 600 / 800 \\
\bottomrule
\end{tabularx}
\par\vspace{3pt}
\begin{minipage}{\textwidth}{\fontsize{9}{10.1}\selectfont \textit{Notes:} All 800-step unified VLM arms use effective batch size 32 (25,600 balanced ROI exposures), AdamW (weight decay 0.0, cosine decay after 40-step linear warmup, gradient clip 0.3), shared dihedral H\&E augmentations ($D_4$: $90^\circ$ rotations and flips), and uniform candidate shuffling per exposure. BridgeJEV seeds~4 and~5 achieve 69.75\% and 68.98\% validation Mean BA.}\end{minipage}
\caption{Cross-Paradigm Optimization Protocol, Image Preprocessing, and Validation-Selected Checkpoints.}
\label{tab:appendix_hyperparams}
\end{table}

\FloatBarrier
\clearpage

\section{Cross-Paradigm Bridge Transfer, Initialization Stability, and 37-Class Paraphrase Robustness}
Table~\ref{tab:appendix_step2} details three additional controlled experiments on the held-out test set ($N = 6{,}211$): (1) attaching PathoBridge to MedGemma-4B AR SFT (\emph{C1}) lifts forward Mean BA by +4.45\,pp (64.04\% $\to$ 68.49\%) yet still suffers 4.35\% two-order flips (270/6,211) and drops Worst-Case BA to 67.32\% (below BridgeJEV's 68.09\%); (2) randomly initializing PathoBridge (\emph{C3}) produces a step-100 residual shock (RMS ratio 1.20 vs.\ 0.46), validation oscillation, higher flips (0.61\% vs.\ 0.23\%), and worse calibrated NLL/ECE (0.965 / 14.56\% vs.\ 0.904 / 11.06\%) despite comparable Mean BA (68.80\% vs.\ 68.14\%); and (3) zero-retraining substitution of all 37 canonical class descriptions with clinical synonyms or surface paraphrases preserves 66.32$\pm$0.48\% and 66.84$\pm$0.22\% three-seed Mean BA for BridgeJEV, remaining ahead of canonical AR VLMs.

\begin{table}[!ht]
\centering
\fontsize{9}{10.4}\selectfont
\setlength{\tabcolsep}{2.4pt}
\renewcommand{\arraystretch}{1.17}
\begin{tabularx}{\textwidth}{@{}Xcccccccc@{}}
\toprule
\multicolumn{9}{@{}l}{\textit{\textcolor{refgray}{(a) Cross-Paradigm Bridge Transfer (C1) and Bridge Initialization Control (C3, Matched Seed~3)}}} \\
\midrule
Model & Sel.\ Step & Early RMS & Mean BA & Macro-F1 & Min Rec. & Worst BA & Flip (\%) $\downarrow$ & TS NLL / ECE \\
\midrule
MedGemma-4B + LoRA (AR SFT) & 800 & -- & 64.04 & 62.64 & 43.32 & 62.86 & \textcolor{warnred}{\textbf{5.46}} & 1.029 / 14.6\% \\
AR-SFT + PathoBridge (C1) & 800 & 0.53 & 68.49 & 66.39 & 44.14 & 67.32 & \textcolor{warnred}{\textbf{4.35}} & 0.914 / 11.2\% \\
Random-Init PathoBridge (C3) & 400 & 1.20 & 68.80 & 66.18 & 43.41 & 68.70 & 0.61 & 0.965 / 14.6\% \\
\rowcolor{bridgebg} \textbf{BridgeJEV (Zero-Init, Seed 3)} & 800 & 0.46 & 68.14 & 65.92 & 45.13 & 68.09 & \textbf{0.23} & 0.904 / 11.1\% \\
\midrule
\multicolumn{9}{@{}l}{\textit{\textcolor{refgray}{(b) Zero-Retraining 37-Class Lexical Generalization (Canonical vs.\ Clinical Synonyms \& Surface Rephrase)}}} \\
\midrule
Model & Canonical BA & \multicolumn{3}{c}{Clinical Synonyms (BA / $\Delta$ / Agree)} & \multicolumn{3}{c}{Surface Rephrase (BA / $\Delta$ / Agree)} & Best-vs-AR \\
\midrule
Patho-R1-7B + LoRA (AR SFT) & 62.59 & \multicolumn{3}{c}{60.78 ($-$1.81, 84.3\%)} & \multicolumn{3}{c}{62.46 ($-$0.13, 80.9\%)} & -- \\
MedGemma-4B + LoRA (AR SFT) & 64.04 & \multicolumn{3}{c}{64.78 (+0.74, 92.5\%)} & \multicolumn{3}{c}{64.04 (+0.00, 88.3\%)} & -- \\
BridgeJEV (Seed 3) & 68.14 & \multicolumn{3}{c}{65.86 ($-$2.28, 86.5\%)} & \multicolumn{3}{c}{66.66 ($-$1.48, 83.5\%)} & +1.82 \\
BridgeJEV (Seed 4) & 67.67 & \multicolumn{3}{c}{66.29 ($-$1.38, 83.1\%)} & \multicolumn{3}{c}{66.77 ($-$0.90, 78.4\%)} & +2.25 \\
BridgeJEV (Seed 5) & 67.98 & \multicolumn{3}{c}{66.81 ($-$1.17, 86.4\%)} & \multicolumn{3}{c}{67.09 ($-$0.89, 86.5\%)} & +2.77 \\
\rowcolor{bridgebg} \textbf{BridgeJEV (3-Seed Mean)} & \textbf{67.93}{\scriptsize$\pm$0.24} & \multicolumn{3}{c}{\textbf{66.32}{\scriptsize$\pm$0.48} ($-$1.61, 85.3\%)} & \multicolumn{3}{c}{\textbf{66.84}{\scriptsize$\pm$0.22} ($-$1.09, 82.8\%)} & \textcolor{gainblue}{\textbf{+2.28}} \\
\bottomrule
\end{tabularx}
\par\vspace{3pt}
\begin{minipage}{\textwidth}{\fontsize{9}{10.1}\selectfont \textit{Notes:} In (a), Early RMS is the PathoBridge-to-projector RMS ratio at step~100 (step~200 for C1); Random-Init (C3) exhibits a 1.20 early residual shock, oscillates on validation (selecting step~400), and degrades calibration and flip stability relative to Zero-Init while reaching statistically comparable Mean BA ($-0.66$\,pp, 95\% CI [$-3.10$, +1.98]). In (b), all 37 candidate descriptions are replaced zero-shot at inference without retraining; Canonical BA uses the same per-dataset averaging convention as Table~2 and Table~S1, and Best-vs-AR reports $\min(\text{Syn.}, \text{Surf.}) - \text{MedGemma AR Canonical BA}$ (64.04\%).}\end{minipage}
\caption{Controlled Cross-Paradigm Bridging (C1), Initialization Stability (C3), and Zero-Retraining 37-Class Clinical Paraphrase Robustness on the Held-Out Test Set ($N = 6{,}211$).}
\label{tab:appendix_step2}
\end{table}

\FloatBarrier
\clearpage

\section{Five-Dataset Sensitivity Audit Excluding LC25000}
Because LC25000 lacks upstream patient identifiers and uses synthetic source buckets, Table~\ref{tab:appendix_no_lc25000} re-evaluates all held-out test predictions on the remaining five datasets ($N = 5{,}411$ ROIs, 32 classes: BCSS, BreakHis-8, HunCRC, SICAPv2, and UniToPatho) without retraining. Every core paradigm ranking and statistical conclusion holds and strengthens: single-pass BridgeJEV achieves 61.58$\pm$0.25\% three-seed Mean BA (61.82\% on matched seed~3), matching five Virchow2+LoRA specialists (61.10\%) while significantly surpassing MedGemma-4B AR SFT (+4.72\,pp$^{\ast}$), Patho-R1-7B AR SFT (+6.01\,pp$^{\ast}$), Native PathJev (+3.98\,pp$^{\ast}$), and Causal Attention + PathoBridge (+3.58\,pp$^{\ast}$) with only 0.24$\pm$0.12\% two-order flips.

\begin{table}[!ht]
\centering
\fontsize{9}{10.4}\selectfont
\setlength{\tabcolsep}{2.4pt}
\renewcommand{\arraystretch}{1.15}
\begin{tabularx}{\textwidth}{@{}Xccccc@{}}
\toprule
Model & 5-DS Mean BA (\%) & Macro-F1 (\%) & Min Rec.\ (\%) & 5-DS Flip (\%) $\downarrow$ & $\Delta$ BA vs.\ BridgeJEV [95\% CI] \\
\midrule
\multicolumn{6}{@{}l}{\textit{\textcolor{refgray}{External Baselines (Contrastive \& Pathology Vision Specialists)}}} \\
CONCH (Linear Probe, 5 heads) & 58.66 & 55.60 & 33.13 & -- & -- \\
PathoCLIP-B (Linear Probe, 5 heads) & 56.92 & 54.28 & 35.06 & -- & -- \\
UNI + LoRA (5 specialists) & 58.53 & 54.04 & 30.05 & -- & -- \\
Digepath + LoRA (5 specialists) & 59.98 & 56.43 & 32.16 & -- & -- \\
Virchow2 (Frozen Linear, 5 heads) & 60.48 & 58.11 & 33.59 & -- & -- \\
Virchow2 + LoRA (5 specialists) & 61.10 & 58.74 & 33.80 & -- & +0.48 [$-$1.61, +2.70]$^{\ddagger}$ \\
\midrule
\multicolumn{6}{@{}l}{\textit{\textcolor{refgray}{Unified Autoregressive VLMs \& Bridged AR Control (Matched Seed~3)}}} \\
Patho-R1-7B + LoRA (AR SFT) & 55.81 & 53.09 & 33.87 & \textcolor{warnred}{\textbf{22.99$^{\dagger}$}} & \textcolor{gainblue}{\textbf{+6.01$^{\ast}$}} [+4.15, +9.96] \\
MedGemma-4B + LoRA (AR SFT) & 57.10 & 55.42 & 32.73 & \textcolor{warnred}{\textbf{6.21$^{\dagger}$}} & \textcolor{gainblue}{\textbf{+4.72$^{\ast}$}} [+1.27, +7.80] \\
AR-SFT + PathoBridge (C1) & 62.26 & 59.74 & 33.35 & \textcolor{warnred}{\textbf{4.93}} & $-$0.44 [$-$2.57, +1.03] \\
\midrule
\multicolumn{6}{@{}l}{\textit{\textcolor{refgray}{Unified Decision-Native Jev Models \& Ablations}}} \\
Native PathJev (C2, no Bridge) & 57.84 & 54.26 & 36.82 & \textcolor{warnred}{\textbf{10.28$^{\dagger}$}} & \textcolor{gainblue}{\textbf{+3.98$^{\ast}$}} [+1.23, +8.21] \\
w/o PathoBridge (Iso-Attn) & 58.69 & 57.21 & 35.03 & 0.35 & +3.13 [$-$0.03, +7.00] \\
Causal Attention + PathoBridge & 58.24 & 54.27 & 28.70 & \textcolor{warnred}{\textbf{30.84$^{\dagger}$}} & \textcolor{gainblue}{\textbf{+3.58$^{\ast}$}} [+0.82, +6.53] \\
Independent Head + PathoBridge & 60.96 & 58.23 & 31.84 & 0.15 & +0.86 [$-$0.32, +2.09] \\
Random-Init PathoBridge (C3) & 62.63 & 59.49 & 32.47 & 0.70 & $-$0.81 [$-$3.83, +2.21] \\
\rowcolor{bridgebg} \textbf{BridgeJEV (Seed 3)} & \textbf{61.82} & \textbf{59.15} & \textbf{34.41} & \textbf{0.26} & Ref. \\
\rowcolor{bridgebg} \textbf{BridgeJEV (3-Seed Mean)} & \textbf{61.58}{\scriptsize$\pm$0.25} & \textbf{59.06}{\scriptsize$\pm$0.08} & \textbf{33.93}{\scriptsize$\pm$1.39} & \textbf{0.24}{\scriptsize$\pm$0.12} & Ref. \\
\rowcolor{bridgebg} \textbf{BridgeJEV (3-Seed Ensemble)} & \textbf{61.88} & \textbf{59.11} & \textbf{32.90} & \textbf{0.17} & Ref. \\
\midrule
\multicolumn{6}{@{}l}{\textit{\textcolor{refgray}{Closed-Set Feature Separability Reference (5 Per-Dataset Linear Heads, No LLM)}}} \\
\rowcolor{diagbg} \textit{Virchow2+SigLIP (5-Head Probe)} & 62.97 & 58.79 & 30.46 & -- & $-$1.39 [$-$3.56, +1.54]$^{\ddagger}$ \\
\bottomrule
\end{tabularx}
\par\vspace{3pt}
\begin{minipage}{\textwidth}{\fontsize{9}{10.1}\selectfont \textit{Notes:} Recomputed directly from held-out test predictions on the five non-LC25000 datasets ($N = 5{,}411$, zero retraining) using identical paired cluster-bootstrap resampling ($B = 2{,}000$, seed~20261201). $^{\ast}$(\textcolor{gainblue}{\textbf{bold blue}}) denotes 95\% CIs strictly above 0; $^{\ddagger}$ compares BridgeJEV 3-seed mean; $^{\dagger}$ flags $>5\%$ two-order flips. Excluding LC25000 preserves every ranking and widens BridgeJEV's margins over MedGemma-4B AR SFT (+4.72\,pp$^{\ast}$), Patho-R1-7B AR SFT (+6.01\,pp$^{\ast}$), Native PathJev (+3.98\,pp$^{\ast}$), and Causal Attention + PathoBridge (+3.58\,pp$^{\ast}$).}\end{minipage}
\caption{Zero-Retraining Five-Dataset Sensitivity Audit Excluding LC25000 ($N = 5,411$ Held-Out Test ROIs, 32 Classes Across BCSS, BreakHis-8, HunCRC, SICAPv2, and UniToPatho). Core Paradigm Rankings and Significant Gains Hold Without LC25000.}
\label{tab:appendix_no_lc25000}
\end{table}

\FloatBarrier
\clearpage

\section{Supplementary Paradigm and Optimization Dynamics Visualizations}
\begin{figure}[!ht]
    \centering
    \includegraphics[width=0.98\textwidth]{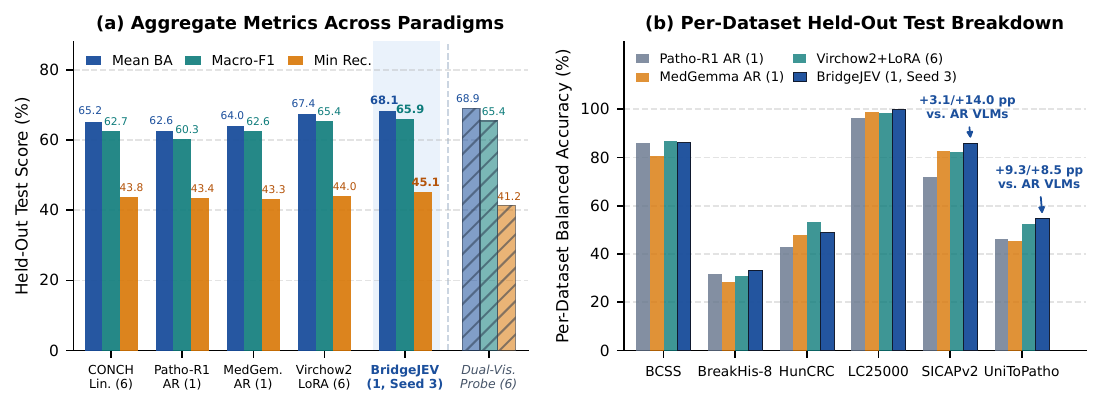}
    \caption{Held-out test comparison across modeling paradigms ($N = 6{,}211$ ROIs, zero-origin axes). (a)~Aggregate metrics for paradigm leaders (matched seed~3 for fine-tuned VLMs; BridgeJEV three-seed mean: 67.93$\pm$0.24\% BA) alongside the hatched six-head LLM-free dual-vision probe reference. (b)~Per-dataset breakdown showing consistent BridgeJEV gains over both unified AR VLMs on SICAPv2 and UniToPatho.}
    \label{fig:supp_paradigm}
\end{figure}

\begin{figure}[!ht]
    \centering
    \includegraphics[width=0.98\textwidth]{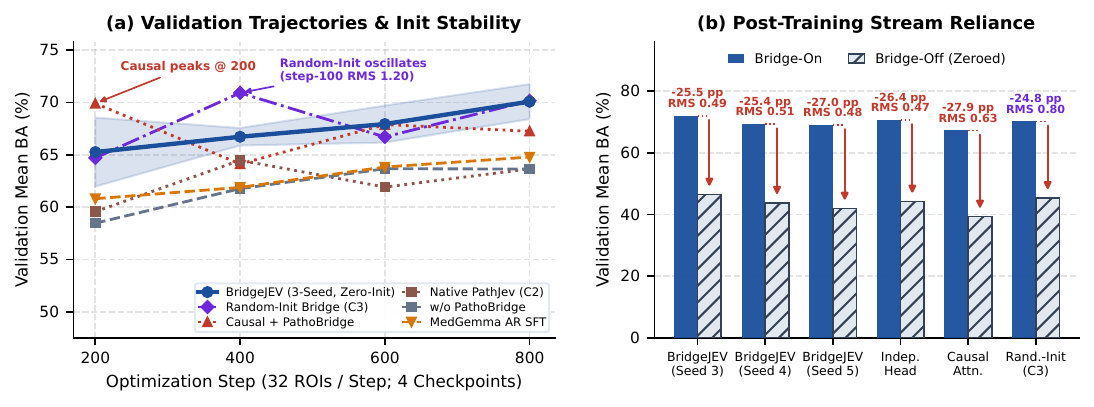}
    \caption{Validation checkpoint trajectories and post-training dual-stream reliance ($N = 660$). (a)~Across checkpoints $\{200, 400, 600, 800\}$, Causal Attention + PathoBridge peaks at step~200 and Random-Init PathoBridge (C3) oscillates after a step-100 residual shock (RMS 1.20), whereas Zero-Init BridgeJEV improves smoothly from 65.26\% to 70.08\% three-seed validation BA. (b)~Zeroing the trained PathoBridge residual at step~800 drops validation BA by $-25.99\pm0.90$\,pp across BridgeJEV seeds.}
    \label{fig:supp_mech}
\end{figure}

Figures~\ref{fig:supp_paradigm} and~\ref{fig:supp_mech} provide zero-origin visual companions to Sections~4.2 and~4.4 of the main paper.

\vspace{8pt}

\end{document}